\documentclass[10pt,twocolumn,letterpaper]{article}
\usepackage[pagenumbers]{cvpr}
\ifdefined\pdfminorversion\pdfminorversion=7\fi
\graphicspath{{figures/}}
\usepackage{mathtools}
\usepackage{array}
\usepackage{colortbl}
\usepackage{tabularx}
\usepackage{dcolumn}
\usepackage{microtype}
\definecolor{cvprblue}{rgb}{0.21,0.49,0.74}
\usepackage[pagebackref,breaklinks,colorlinks,allcolors=cvprblue]{hyperref}
\usepackage[capitalize,nameinlink]{cleveref}

\newcommand{\method}{\textnormal{\textsc{JAM}}}

\newcommand{\Loss}{\mathcal{L}}
\newcolumntype{d}[1]{D{.}{.}{#1}}
\newcommand{\TableStyle}{%
    \small
    \setlength{\tabcolsep}{3.5pt}%
    \renewcommand{\arraystretch}{1.0}%
    \setlength{\heavyrulewidth}{0.65pt}%
    \setlength{\lightrulewidth}{0.35pt}%
    \setlength{\cmidrulewidth}{0.3pt}}
\newcommand{\TableCompact}{\TableStyle\footnotesize}
\newcommand{\TableHead}[1]{\multicolumn{1}{c}{#1}}
\def\TableBest#1{\TableBoldParts#1\relax}
\def\TableBoldParts#1.#2\relax{\mathbf{#1}.\mathbf{#2}}
\newcommand{\TableDecimalFormat}{3.2}
\newcommand{\TableSecond}[1]{%
    \multicolumn{1}{D{.}{\underline{.}}{\TableDecimalFormat}}{\TableUnderlineParts#1\relax}}
\newcommand{\TableSecondLast}[1]{%
    \multicolumn{1}{D{.}{\underline{.}}{\TableDecimalFormat}@{}}{\TableUnderlineParts#1\relax}}
\def\TableUnderlineParts#1.#2\relax{\underline{#1}.\underline{#2}}
\newcommand{\TableDash}{\multicolumn{1}{c}{\textemdash}}

\newcommand{\JAMTitle}{JAM: A Joint-Embedding Predictive Action Model for Visual Robot Control}
\title{\JAMTitle}
\author{%
  Yanxu Meng$^{*}$, Yibin Yan$^{*}$, Ya Zhang, Weidi Xie\\[3pt]
  School of Artificial Intelligence, Shanghai Jiao Tong University%
}
\hypersetup{
  pdftitle={\JAMTitle},
  pdfauthor={Yanxu Meng, Yibin Yan, Ya Zhang, Weidi Xie}
}

\usepackage{atbegshi,balance}

\AtBeginShipout{%
    \ifnum\value{page}=\numexpr\getpagerefnumber{arxiv:references-end}-1\relax
        \balance
    \fi
}

\begin{document}
\twocolumn[{%
    \renewcommand{\twocolumn}[1][]{#1}%
    \maketitle
    \begin{minipage}{\textwidth}
    \centering
    \includegraphics[width=\linewidth]{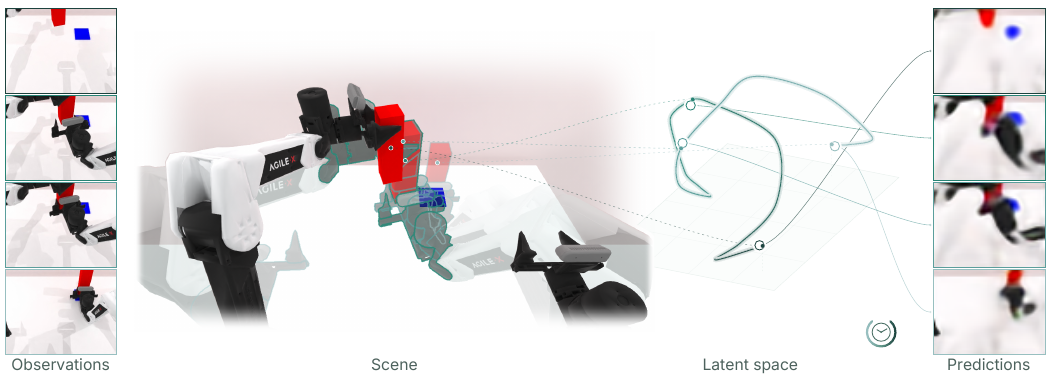}
    \captionsetup{hypcap=false}
    \captionof{figure}{\textbf{Predictive visual states connect observation history to action.}
    Multi-view observations form scene states for prediction and action
    generation; new observations update the history.
    Temporal overlays and latent paths illustrate scene evolution.
    Image decodes are diagnostic readouts of the predicted trajectory in this unified latent space.}
    \label{fig:teaser}
\end{minipage}
\par\medskip

}]
\begin{abstract}
\brokenpenalty=10000
World action models (WAMs) provide temporal supervision for robot control by predicting how observations evolve in demonstrations.
Existing approaches, however, commonly predict targets in a fixed visual representation space, or rely on costly sampling-based planning over visual goals rather than direct language-guided control.
We introduce \method{}, a Joint-Embedding Predictive Action Model for multi-view, language-guided robot control that encodes each observation into a single state token for causal modeling over the observation history.
Trained end-to-end with transition and action losses, \method{} learns a single representation for both dynamics and control.
Within this embedding space, the shared causal predictor serves as both a world model and a control policy.
Given an action segment, it forecasts the next state transition; given a language instruction, it jointly generates an action chunk and predicts the resulting state change.
At deployment, our 0.09B policy generates action chunks in closed loop from a history of multi-view RGB observations and language instructions, without proprioceptive input.
With a single forward pass per chunk, it runs $10.1\times$ and $20.1\times$ faster than $\pi_{0.5}$ and Fast-WAM, while achieving 98.4\% average success on LIBERO. On RoboTwin~2.0, a 0.37B variant reaches 84.64\% average success.
The code and model checkpoints will be publicly available at \url{https://mengmouxu.github.io/Jam/}.

\end{abstract}

\section{Introduction}
\label{sec:introduction}

Robot demonstrations couple language-guided behavior with the visual consequences of executed actions.
A policy learns which actions to generate from an instruction and observation history, while an action-conditioned world model learns how the scene changes under those actions.
Both depend on which information the visual representation preserves.
For efficient multi-view manipulation, a central challenge is to learn a compact scene history that retains the information needed for both dynamics prediction and action generation.
World action models (WAMs)~\cite{zhu2025unified,li2026causal,bi2026motus,kim2026cosmos} bring these objectives together through predictive supervision.
We investigate how their visual state and temporal model can be jointly learned for language-guided control.

Existing predictive models differ in how their visual states are learned and used for control.
Video-based WAMs commonly predict reconstruction-trained VAE latents~\cite{rombach2022high,agarwal2025cosmos,wan2025wan}.
Fast-WAM~\cite{yuan2026fast} retains this video supervision while generating actions directly at deployment.
These fixed visual targets cannot adapt to predictive and action supervision during policy training.
Within the joint-embedding predictive architecture (JEPA) framework~\cite{assran2023self,bardes2024revisiting}, LeWorldModel (LeWM)~\cite{maes2026leworldmodel} jointly learns visual states and action-conditioned dynamics, but selects actions through Cross-Entropy Method (CEM) search toward a visual goal.

We introduce \method{}, a Joint-Embedding Predictive Action Model that uses one learned scene token per multi-view observation as the common interface for dynamics and control (\cref{fig:teaser}).
A shared causal predictor processes the resulting history under two forms of conditioning.
Given the recorded action segment, it predicts the latent transition to the next observation.
Given a language instruction, it produces features for generating an action chunk and predicts the scene transition over the same horizon.
The two modes share both the visual representation and the temporal modeling parameters.
Consequently, supervision from demonstrated action consequences directly trains the history-processing network used by the language-guided policy.

The same encoder produces observed states and future targets, and the transition loss updates it through both encoded endpoints.
Action supervision further shapes the representation used to generate behavior.
Learning the prediction targets also introduces a challenge: predictive objectives can favor slowly varying features and suppress the scene changes needed for manipulation~\cite{sobal2022joint,karmann2026motionjepa}.
We therefore combine subspace distributional regularization~\cite{zhao2026sub,wu2026visreg} with motion alignment~\cite{karmann2026motionjepa}.
The former encourages feature diversity, while the latter aligns state displacements with encoded image differences.
Together with transition and action supervision, these constraints encourage the compressed scene state to retain information about both the scene and its evolution.

This shared state provides a lightweight interface for closed-loop execution.
Multi-view fusion produces a temporal sequence with one token per observation, and the language-conditioned policy generates an action chunk in a single forward pass.
New observations then refresh the history for the next query.
On the 40 LIBERO tasks, \method{} achieves 98.4\% average success with a 0.09B policy, excluding its frozen text encoder, and a model-query latency of 25.7\,ms.
Training takes approximately 2.0 hours on four A100 GPUs without external embodied pretraining.
Under the same LIBERO training budget, the action-imitation-only variant reaches 88.0\%, compared with 98.4\% for the complete objective.
Frozen readouts on LIBERO further characterize the state and motion information retained in the 384-dimensional scene representation.
The same framework extends to bimanual manipulation on RoboTwin~2.0, where the 0.37B variant achieves 84.64\% average success across Clean and Random conditions.

We make three contributions.
(1)~We formulate dynamics prediction and language-guided action generation through a shared causal predictor over a compact multi-view scene history, with one learned state token per observation (\cref{sec:method}).
(2)~We jointly optimize observed states, future targets, and the policy, combining transition and action supervision with distributional regularization and motion alignment to encourage informative predictive states.
(3)~We demonstrate competitive LIBERO control at low model and training costs, extend the framework to RoboTwin~2.0, and analyze the learned representation through control ablations and frozen state and motion readouts.

\section{Related work}
\label{sec:related_work}

\paragraph{VLAs and WAMs}
use pretrained knowledge for robot control.
RT-2, OpenVLA, $\pi_0$, and $\pi_{0.5}$ transfer visual and semantic
knowledge from large vision--language models into direct action
policies~\cite{brohan2023rt,kim2024openvla,black2024pi_0,intelligence2025pi_,li2024cogact,kim2025fine,shukor2025smolvla,bu2025univla,yuan2026qwen,bjorck2025gr00t}.
Large-scale video generative pretraining supplies a complementary
dynamics prior through explicit prediction of scene evolution, as in
Cosmos Policy and DreamZero~\cite{du2023learning,wu2024unleashing,hu2024video,kim2026cosmos,ye2026world}.
Video-based policies and WAMs couple action learning to this
visual or latent evolution, connecting actions to their physical
consequences to support
generalization~\cite{hu2024video,zhu2025unified,li2026causal,wang2026openwam,yu2026openwam,zhou2026zero,xin2026prismwam}.
The same predictive principle also augments VLAs through visual
subgoals and future-feature
supervision~\cite{zhao2025cot,sun2026vla,lin2026jepa,wu2026foundation}.
Explicit future-video generation incurs iterative synthesis cost;
Fast-WAM reduces this cost while retaining video
co-training~\cite{yuan2026fast}.
Efficient inference can still leave predictive supervision in
reconstruction-trained video latents, where appearance and physical
state are entangled and action-relevant changes need not be
emphasized~\cite{yuan2026fast,xin2026prismwam}.

\paragraph{JEPAs}
such as I-JEPA and V-JEPA established masked feature prediction
as an effective way to learn representations for image recognition
and motion understanding without pixel
reconstruction~\cite{assran2023self,bardes2024revisiting}.
Later video models extend these gains to action anticipation and
dense visual understanding~\cite{assran2025v,mur2026v}.
Because the target space is learned, avoiding constant embeddings
is part of the objective.
Momentum teachers stabilize feature
targets~\cite{assran2023self,bardes2024revisiting}, while explicit regularizers
such as VICReg and LeJEPA constrain feature variance, covariance,
or Gaussianity~\cite{bardes2021vicreg,balestriero2025lejepa,klindt2026does,kuhn2026levjepa,zhao2026sub,wu2026visreg}.
These distributional constraints allow both sides of an alignment
objective to adapt together.
Feature diversity alone does not specify which changes to retain:
temporal alignment can favor slowly varying
content~\cite{sobal2022joint}.
Motion-focused JEPAs and related temporal-difference methods
additionally supervise visual changes through optical-flow or
difference-feature
objectives~\cite{bardes2023mc,daithankar2026you,karmann2026motionjepa}.

\begin{figure}[tbp]
    \centering
    \includegraphics[width=\linewidth]{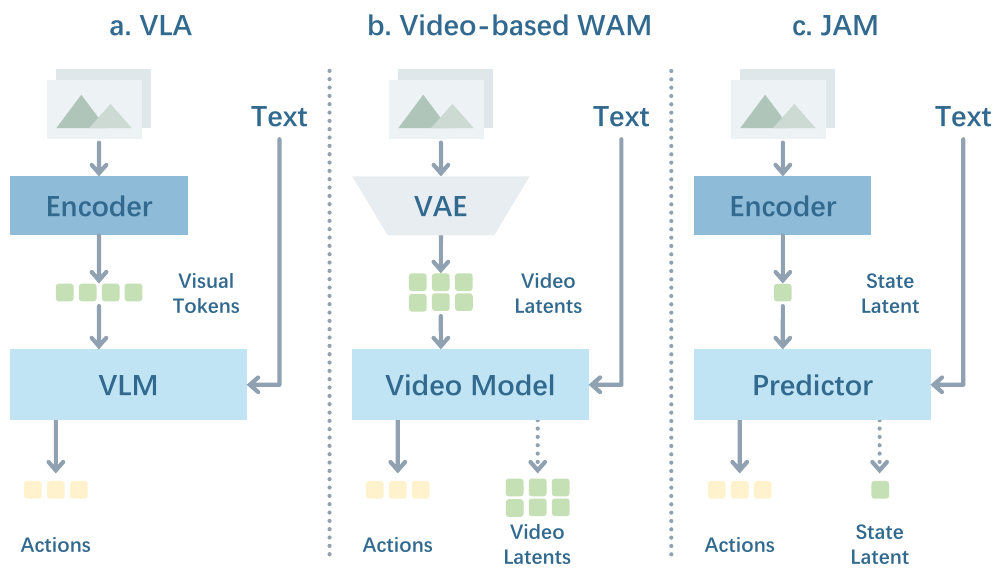}
    \caption{\textbf{\method{} learns its visual target space with the policy.}
    (a) A VLA maps image tokens and language to actions.
    (b) A video-based WAM additionally predicts video latents defined
    by a pretrained VAE.
    (c) \method{} compresses each multi-view observation into one scene
    state and jointly learns its encoder, latent transitions, and actions.
    The same encoder defines observed states and future targets, so
    their coordinates adapt to the predictive and control objectives.
    Gray denotes frozen modules or encoder layers.}
    \label{fig:paradigms}
\end{figure}

\paragraph{Latent models for control}
must connect predicted state changes to executable
actions~\cite{klindt2026does,liu2026odeworld}.
Pretrained encoders provide reusable visual features for learning
transitions and policies, with the backbone kept fixed in DINO-WM,
V-JEPA~2-AC, and latent WAMs~\cite{zhou2024dino,assran2025v,zhou2026patch,chen2026lawam,yang2026lila,lin2026jepa}.
To let dynamics learning also shape the visual features, LeWM,
INTACT, and related models train the encoder together with the
predictor~\cite{sobal2026learning,maes2026leworldmodel,yan2026forward,zhang2026delta,vujinovic2026act,hegde2026lewam,fu2026lewam,sun2026intact}.
Learned action interfaces turn this dynamics knowledge into direct
actions with less online trajectory search~\cite{nguyen2026latent,sun2026intact,fu2026lewam}.
\method{} couples these functions through a shared causal predictor
whose world model and control policy losses jointly shape multi-view scene
states for language-guided control (\cref{fig:paradigms}).

\section{Method}
\label{sec:method}
\begin{figure*}[tp]
    \centering
    \includegraphics[width=\textwidth]{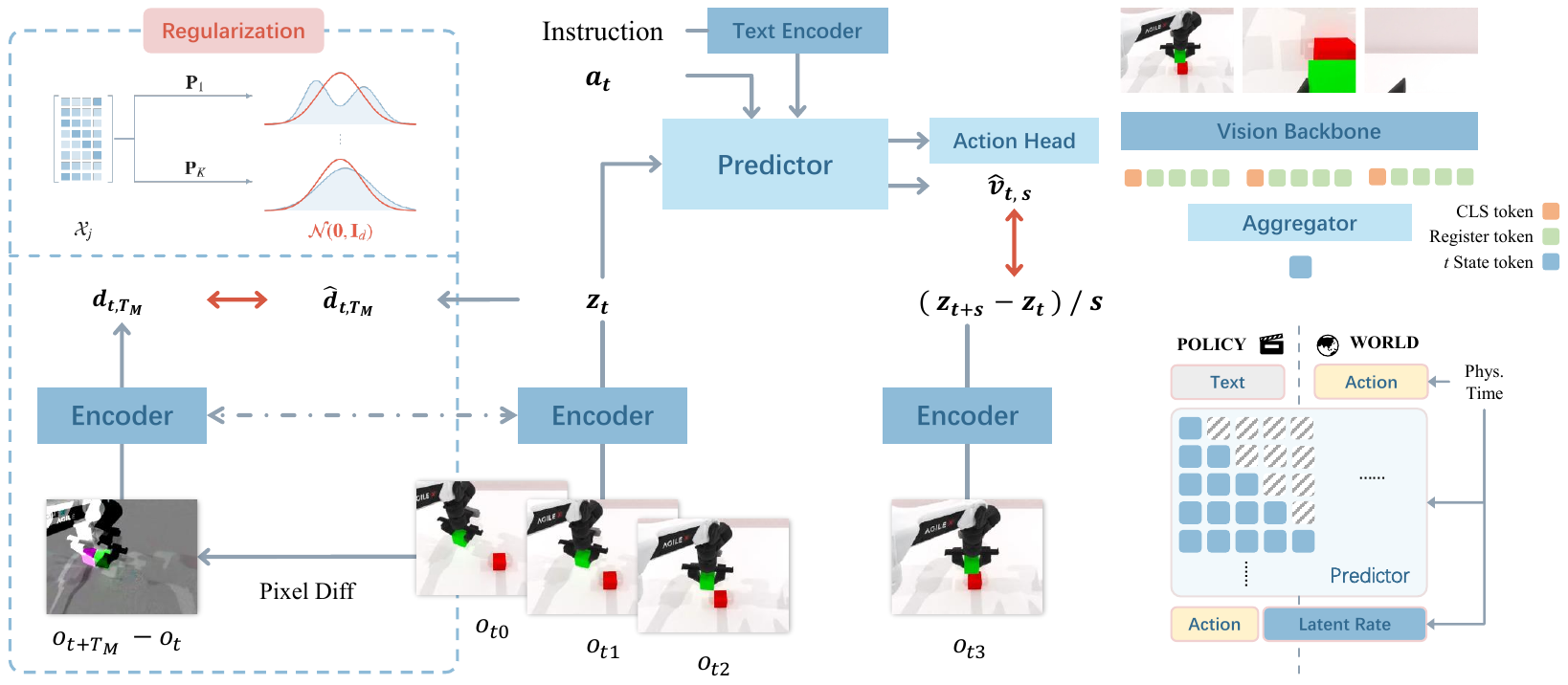}
    \caption{\textbf{JAM architecture.}
    A shared causal predictor supports the world model, conditioned on
    demonstrated actions, and the control policy, conditioned on language.
    Both predict latent velocities $\widehat{\mathbf{v}}_{t,s}$ over an
    interval $s$ ($\tau$ for world, $T$ for policy); the policy also produces
    action chunks.
    Subspace VISReg regularizes projected features toward a Gaussian
    distribution, while motion alignment matches scene displacements to
    image-difference features.
    Insets show visual aggregation and temporal conditioning.}
    \label{fig:architecture}
\end{figure*}

\method{} learns a compact scene representation jointly for dynamics
prediction and language-guided control (\cref{fig:architecture}).
Each multi-view observation is encoded into one scene token.
A shared causal transformer processes the resulting history,
with demonstrated actions conditioning next-observation prediction
and language instructions conditioning action-chunk generation
and endpoint-transition prediction.
Both modes share the visual encoder, temporal predictor,
and latent-rate head, while the policy additionally uses an action head.

\subsection{Problem formulation}
\label{sec:problem}

At time $t$, the policy receives a language instruction $\ell$ and an
observation history
$\mathcal{O}_t=(\mathbf{o}_{t_1},\ldots,\mathbf{o}_{t_n})$, where $t_n=t$
and each observation contains $V$ synchronized RGB views.
The visual encoder maps each observation to a scene state
$\mathbf{z}_{t_j}=f_{\mathrm{enc}}(\mathbf{o}_{t_j})\in\mathbb{R}^{D}$.
The resulting state history is
$\mathbf{Z}_t=(\mathbf{z}_{t_1},\ldots,\mathbf{z}_{t_n})$.
From this history and the instruction, the policy predicts an action
chunk $\widehat{\mathbf{a}}_{t,T}$ covering the next $T$ seconds.

During training, we use two prediction branches.
The world branch, indexed by $\omega$, predicts the transition to the
next observation from the demonstrated actions executed over the
intervening interval $\tau$.
The policy branch, indexed by $\pi$, predicts an action chunk and,
in parallel, the latent transition over its horizon $T$.
Both transition targets are constructed from observations in the
demonstration.

For an interval $s\in\{\tau,T\}$, we express the transition as an average
latent velocity
$\mathbf{v}_{t,s}=(\mathbf{z}_{t+s}-\mathbf{z}_t)/s$.
A predicted velocity defines the corresponding future state through
$\widehat{\mathbf{z}}_{t+s}
=\mathbf{z}_t+s\widehat{\mathbf{v}}_{t,s}$.
This parameterization allows the two branches to use the same
interval-conditioned readout.

\subsection{Visual state representation}
\label{sec:encoding}

The visual encoder consists of a DINOv3-initialized ViT
backbone~\cite{simeoni2025dinov3} and an MLP Aggregator.
The backbone extracts class and register tokens from each view.
We concatenate these tokens in a fixed camera order and map them
through the Aggregator to obtain one scene state $\mathbf{z}_t$.

Fusing the views before temporal modeling gives both branches a common
scene representation.
Transitions are expressed as displacements in this shared space, and
a history of $n$ observations contains $n$ scene tokens.
The same encoder produces the observed states and the future targets.
Its trainable ViT blocks and the Aggregator are optimized jointly with
the predictor using the objectives in \cref{sec:training_objective}.

\subsection{Shared causal predictor}
\label{sec:predictor}

We implement both branches with one causal transformer.
At every position $t_j$ of the state history, the predictor reads the prefix $\mathbf{Z}_{t_j}=(\mathbf{z}_{t_1},\ldots,\mathbf{z}_{t_j})$ and produces a contextual feature
\begin{equation}
    \mathbf{h}^{c}_{t_j}=\mathrm{Pred}(\mathbf{Z}_{t_j};c),\qquad c\in\{\omega,\pi\},
    \label{eq:predictor_features}
\end{equation}
so predictions for all history positions are computed in parallel during training.
Sharing these temporal parameters extends joint encoder--predictor learning~\cite{maes2026leworldmodel} to the features from which the policy generates actions and the world model predicts transitions.

\paragraph{Conditional temporal modeling.}

The predictor stacks transformer blocks composed of causal self-attention, cross-attention, and a feed-forward network.
Self-attention aggregates the observed scene-token history under a causal mask, using observation timestamps $t_j$ as positional coordinates to encode the temporal spacing between observations.
Cross-attention uses the resulting scene features to query the condition tokens associated with each branch.
In the world branch, each scene position attends to its corresponding demonstrated action segment $\mathbf{a}_{t_j}$, covering the interval to the next observation.
Each action token includes the action value, its onset relative to $t_j$, and its duration, aligning controls with visual transitions across different sampling rates.
In the policy branch, all scene positions attend to the instruction tokens, obtained from a frozen text encoder~\cite{zhai2023sigmoid} followed by a trainable projection.

\paragraph{Readouts.}

We use a shared latent-rate head $R$ for both branches, giving
$\widehat{\mathbf{v}}^{\omega}_{t,\tau}=R(\mathbf{h}^{\omega}_t;\tau)$ and
$\widehat{\mathbf{v}}^{\pi}_{t,T}=R(\mathbf{h}^{\pi}_t;T)$.
An action head $A$ decodes the control policy's chunk as
$\widehat{\mathbf{a}}_{t,T}=A(\mathbf{z}_t,\mathbf{h}^{\pi}_t,\ell)$.

The latent-rate head $R$ adds an embedding of the requested interval to the contextual feature and maps it to an average latent velocity through an MLP~\cite{zhang2026delta}.
The action head $A$ uses a transformer decoder with time-conditioned queries for the action steps~\cite{zhao2023learning}.
These queries attend to the current scene state $\mathbf{z}_t$, the temporal feature $\mathbf{h}^{\pi}_t$, and the instruction tokens to predict the action chunk in parallel.
The policy feature $\mathbf{h}^{\pi}_t$ thus receives supervision from both transition prediction and action generation.

\begin{figure*}[tp]
    \centering
    \includegraphics[width=0.94\linewidth]{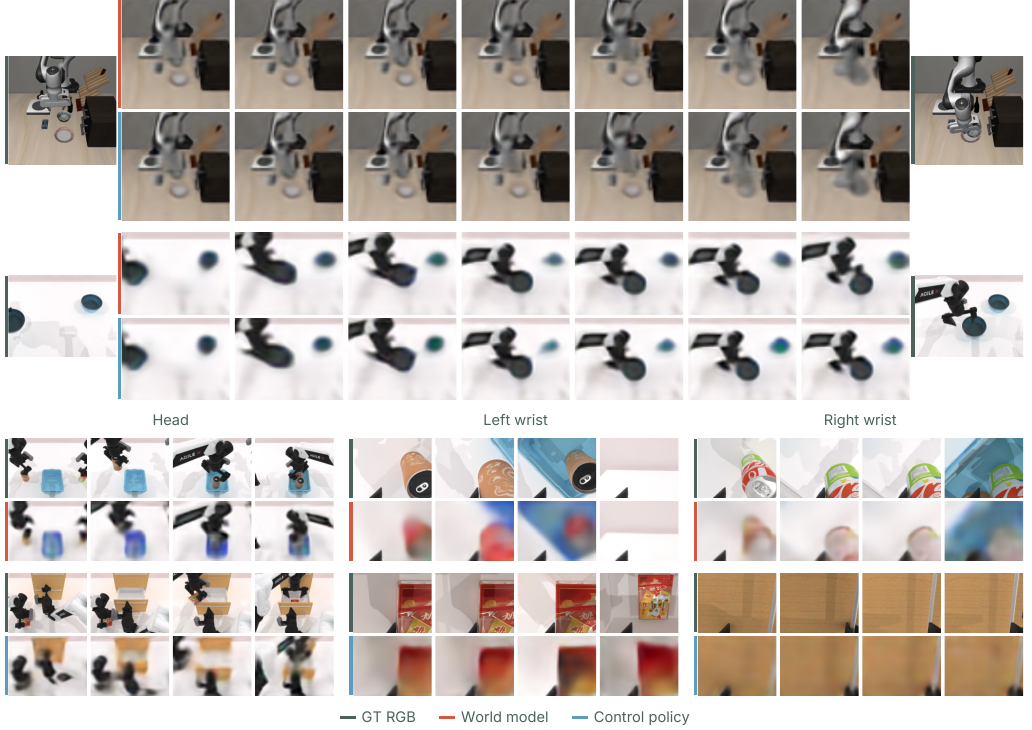}
    \caption{\textbf{Decoding recursive latent forecasts.}
    The upper sequences compare world model and control policy forecasts
    for LIBERO bowl placement and RoboTwin bowl stacking, with input and
    final RGB references.
    Lower panels show synchronized head and wrist views for can placement
    (GT RGB and world model) and drawer insertion (GT RGB and control policy),
    each at four matched times.}
    \label{fig:representation_visualizations}
\end{figure*}

\subsection{Joint training}
\label{sec:training_objective}
\begin{table*}[t]
\centering
\captionsetup[table]{position=top,skip=4pt}
\caption{\textbf{LIBERO results.}
We compare success across four ten-task suites and inference cost for VLA, video-based, and latent-predictive policies.
All query latencies are measured locally on A100 GPUs.
PT. denotes external embodied pretraining.}
\label{tab:main_results}
\TableStyle
\newcommand{\LiberoHead}[1]{\TableHead{\makebox[0.080\textwidth]{#1}}}
\newcommand{\LiberoLatencySecond}[1]{%
    \multicolumn{1}{D{.}{\underline{.}}{4.2}}{\TableUnderlineParts#1\relax}}
\begin{tabular*}{\textwidth}{@{\extracolsep{\fill}}l c d{1.2} d{4.2} *{5}{d{3.2}}@{}}
\toprule
& & \multicolumn{2}{c}{Model cost} & \multicolumn{5}{c}{LIBERO success (\%) $\uparrow$} \\
\cmidrule(lr){3-4}\cmidrule(l){5-9}
\makebox[0.20\textwidth][l]{Policy} & PT. & \TableHead{Params. (B)} & \TableHead{Latency (ms) $\downarrow$} & \LiberoHead{Spatial} & \LiberoHead{Object} & \LiberoHead{Goal} & \LiberoHead{Long} & \LiberoHead{Average} \\
\midrule
\multicolumn{9}{@{}l}{\footnotesize\color{black!60}\textit{Vision--language--action models}} \\
OpenVLA~\cite{kim2024openvla} & $\checkmark$ & 7.5 & 223.9 & 84.7 & 88.4 & 79.2 & 53.7 & 76.5 \\
OpenVLA-OFT~\cite{kim2025fine} & $\checkmark$ & 7.5 & \LiberoLatencySecond{85.1} & 97.6 & 98.4 & 97.9 & 94.5 & 97.1 \\
$\pi_{0.5}$~\cite{intelligence2025pi_} & $\checkmark$ & 3.3 & 259.1 & 98.8 & 98.2 & 98.0 & 92.4 & 96.9 \\
\addlinespace[3pt]
\multicolumn{9}{@{}l}{\footnotesize\color{black!60}\textit{Video-based action models}} \\
LingBot-VA~\cite{li2026causal} & $\checkmark$ & 5.3 & 4159.7 & 98.5 & \TableSecond{99.6} & 97.2 & \TableBest{98.5} & \TableSecondLast{98.5} \\
Cosmos Policy~\cite{kim2026cosmos} & $\times$ & 2.0 & 651.8 & 98.1 & \TableBest{100.0} & 98.2 & \TableSecond{97.6} & \TableSecondLast{98.5} \\
Fast-WAM~\cite{yuan2026fast} & $\times$ & 6.0 & 515.7 & 98.2 & \TableBest{100.0} & 97.0 & 95.2 & 97.6 \\
\addlinespace[3pt]
\multicolumn{9}{@{}l}{\footnotesize\color{black!60}\textit{Latent-predictive policies}} \\
LaWAM~\cite{chen2026lawam} & $\checkmark$ & 2.3 & 208.9 & \TableBest{99.4} & \TableSecond{99.6} & \TableSecond{98.4} & 97.0 & \TableBest{98.6} \\
JEPA-WAM~\cite{lin2026jepa} & $\times$ & 1.4 & 162.1 & 95.6 & 99.4 & 97.2 & 94.6 & 96.7 \\
\midrule
\textbf{\method{} (ours)} & $\times$ & 0.09 & \TableBest{25.7} & \TableSecond{99.2} & \TableSecond{99.6} & \TableBest{99.6} & 95.0 & 98.4 \\
\bottomrule
\end{tabular*}
\end{table*}

\begin{figure*}[tp]
    \centering
    \includegraphics[width=\linewidth]{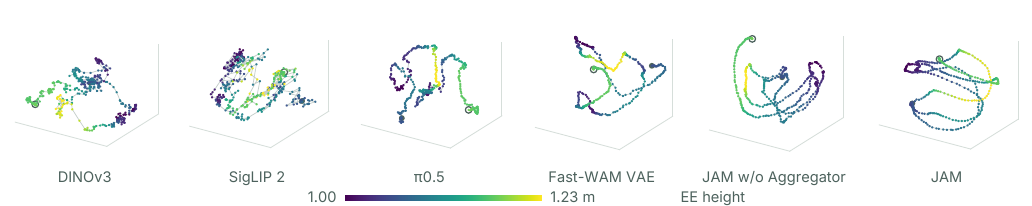}
    \caption{\textbf{One trajectory across six visual interfaces.}
    Independent 3D PCA of the same 398 LIBERO frames;
    colors show end-effector height, and open/filled markers denote start/end.
    JAM w/o Aggregator reads the jointly adapted DINOv3 features before scene fusion.
    Distances are not comparable across panels.}
    \label{fig:latent_trajectories}
\end{figure*}

The model is trained end-to-end with a transition loss $\Loss_{\mathrm{trans}}$ and an action loss $\Loss_{\mathrm{action}}$.
Given that the visual encoder produces both the observed states and the prediction targets, the transition loss admits shortcuts that make the states easier to predict rather than more informative: (i) collapsing them to a constant~\cite{balestriero2025lejepa,klindt2026does}, or (ii) retaining slowly varying appearance while suppressing the faster changes of manipulation~\cite{sobal2022joint,karmann2026motionjepa}.
We therefore introduce two respective regularization terms: distributional regularization $\mathcal{R}_{\mathrm{dist}}$ and motion alignment $\mathcal{R}_{\mathrm{motion}}$.
The complete objective is
\begin{equation}
    \Loss=\Loss_{\mathrm{trans}}+\Loss_{\mathrm{action}}
          +\mathcal{R}_{\mathrm{dist}}
          +\mathcal{R}_{\mathrm{motion}},
    \label{eq:joint_loss}
\end{equation}
where each term is weighted by a scalar coefficient.

\paragraph{Transition and action losses.}

We supervise the world and policy branches by matching their predicted latent velocities to $\mathbf{v}_{t,s}=(\mathbf{z}_{t+s}-\mathbf{z}_t)/s$, with $s\in\{\tau,T\}$.
The transition loss is
$\Loss_{\mathrm{trans}}=\lambda_{\omega}\operatorname{MSE}(\widehat{\mathbf{v}}^{\omega}_{t,\tau},\mathbf{v}_{t,\tau})+\lambda_{\pi}\operatorname{MSE}(\widehat{\mathbf{v}}^{\pi}_{t,T},\mathbf{v}_{t,T})$.

Gradients from the transition MSE pass through both encoded endpoints, $\mathbf{z}_t$ and $\mathbf{z}_{t+s}$, so the observed embeddings and future prediction targets are learned jointly with the predictor~\cite{maes2026leworldmodel}.
Action-conditioned prediction encourages these embeddings to retain state information that explains demonstrated scene transitions.
The instruction-conditioned policy integrates this state information with the semantics of $\ell$, while its transition and action objectives jointly adapt the visual features to task requirements.
The action loss $\Loss_{\mathrm{action}}$ supervises the predicted chunk $\widehat{\mathbf{a}}_{t,T}$ with the dataset-specific demonstration labels described in \cref{sec:setup}.

\paragraph{Distributional regularization.}

LeWM~\cite{maes2026leworldmodel} regularizes embeddings across the batch separately at each time step.
In multi-task data, however, scene identity alone can make the batch diverse while each sequence stays constant, \eg, $\mathbf{z}_{b,t}=\mathbf{c}_b$.
We therefore gather embeddings across trajectories and time steps into a set $\mathcal{X}$, shuffle it, and split it into small pools $\{\mathcal{X}_j\}$, so that states from different times of one sequence enter the same distribution estimate.
Following Sub-JEPA~\cite{zhao2026sub}, the pools are projected and regularized in $K$ fixed low-dimensional subspaces:
\begin{equation}
    \mathcal{S}(\mathcal{X})=\frac{1}{K}\sum_{k=1}^{K}\sum_{j}
    \frac{|\mathcal{X}_j|}{|\mathcal{X}|}\,
    \mathcal{V}(\mathbf{P}_k\mathcal{X}_j),
    \label{eq:subspace_reg}
\end{equation}
where $\mathbf{P}_k\in\mathbb{R}^{d\times D}$ with $d<D$ has fixed orthonormal rows.
Within each projected pool, the VISReg loss $\mathcal{V}$~\cite{wu2026visreg} encourages a centered, unit-scale Gaussian $\mathcal{N}(\mathbf{0},\mathbf{I}_d)$ through centering, scaling, and Gaussian-shape matching (\cref{fig:architecture}, upper left).
We apply $\mathcal{S}$ to the scene states $\mathcal{Z}$ and to the difference features $\mathcal{D}$ used in motion alignment, which are learned targets as well: $\mathcal{R}_{\mathrm{dist}}=\lambda_z\mathcal{S}(\mathcal{Z})+\lambda_d\mathcal{S}(\mathcal{D})$.

\paragraph{Motion alignment.}

Distributional regularization alone does not prevent feature suppression of faster changes~\cite{sobal2022joint}, since slowly varying appearance already makes the states diverse.
Signed image differencing suppresses static appearance while preserving temporal variation in pixel space.
We therefore align latent displacements with encoded image differences~\cite{karmann2026motionjepa,daithankar2026you}.
For $0<T_M\leq T$, the shared ViT and a separate Aggregator encode $\mathbf{o}_{t+T_M}-\mathbf{o}_t$ into $\mathbf{d}_{t,T_M}$.
An MLP predicts
$\widehat{\mathbf{d}}_{t,T_M}=\operatorname{MLP}(\mathbf{z}_{t+T_M}-\mathbf{z}_t)$
from the state displacement (\cref{fig:architecture}).
The loss $\mathcal{R}_{\mathrm{motion}}=\operatorname{MSE}(\widehat{\mathbf{d}}_{t,T_M},\mathbf{d}_{t,T_M})$
encourages latent state changes to retain this dynamic information and updates both the scene states and the difference branch.

\subsection{Closed-loop inference}
\label{sec:inference}
The decoded world model and control policy forecasts in \cref{fig:representation_visualizations} illustrate scene evolution from a shared observed history.
At deployment, the control policy processes the encoded RGB history and instruction to produce the next action chunk.
Its action head reads observed-state features directly.
Executing a prefix of the chunk yields new observations, which refresh the history for the next query.
This repeated observation--action cycle updates control from RGB history and language.
Dataset-specific action representations and execution schedules are specified in \cref{sec:setup}.

\section{Experiments}
\label{sec:experiments}

\setcounter{topnumber}{1}
\begin{table}[t]
\captionsetup[table]{position=top,skip=4pt}
\centering
\caption{\textbf{RoboTwin 2.0 success (\%).}
Clean and Random are evaluation conditions; Average is their mean.}
\label{tab:robotwin_results}
\TableStyle
\renewcommand{\TableDecimalFormat}{2.3}
\setlength{\tabcolsep}{2pt}
\begin{tabularx}{\linewidth}{@{}X c d{2.2} *{3}{d{2.3}}@{}}
\toprule
Policy & PT. & \TableHead{Params (B)} & \TableHead{Clean} & \TableHead{Random} & \TableHead{Average} \\
\midrule
\multicolumn{6}{@{}l}{\footnotesize\color{black!60}\textit{Classical policies (50 Clean/task for training)}} \\
ACT~\cite{zhao2023learning} & $\times$ & 0.08 & 29.74 & 1.74 & 15.74 \\
DP~\cite{chi2025diffusion} & $\times$ & 0.10 & 28.04 & 0.64 & 14.34 \\
\addlinespace[3pt]
\multicolumn{6}{@{}l}{\footnotesize\color{black!60}\textit{Vision--language--action models (mixed data)}} \\
$\pi_0$~\cite{black2024pi_0} & $\checkmark$ & 3.3 & 65.92 & 58.40 & 62.16 \\
$\pi_{0.5}$~\cite{intelligence2025pi_} & $\checkmark$ & 3.3 & 82.74 & 76.76 & 79.75 \\
SmolVLA~\cite{shukor2025smolvla} & $\checkmark$ & 0.45 & 59.44 & 61.32 & 60.38 \\
X-VLA~\cite{zheng2026x} & $\checkmark$ & 0.9 & 72.80 & 72.84 & 72.82 \\
StarVLA-OFT~\cite{ye2026starvla} & $\times$ & 4.5 & 88.18 & 88.32 & 88.25 \\
\addlinespace[3pt]
\multicolumn{6}{@{}l}{\footnotesize\color{black!60}\textit{Video-based action models (mixed data)}} \\
LingBot-VA~\cite{li2026causal} & $\checkmark$ & 5.3 & \TableBest{92.90} & \TableSecond{91.50} & \TableBest{92.20} \\
Motus~\cite{bi2026motus} & $\checkmark$ & 8.0 & 88.66 & 87.02 & 87.84 \\
Fast-WAM~\cite{yuan2026fast} & $\times$ & 6.0 & \TableSecond{91.88} & \TableBest{91.78} & \TableSecondLast{91.83} \\
\midrule
\textbf{\method{} Small} & $\times$ & 0.09 & 74.84 & 70.04 & 72.44 \\
\textbf{\method{} Base} & $\times$ & 0.37 & 85.44 & 83.84 & 84.64 \\
\bottomrule
\end{tabularx}

\end{table}
\begin{table}[t]
\captionsetup[table]{position=top,skip=4pt}
\centering
\caption{\textbf{LIBERO ablations (\%).}
All variants share the same training budget and evaluation protocol.}
\label{tab:ablations}
\TableStyle
\begin{tabularx}{\linewidth}{@{}X d{2.2}@{}}
\toprule
Variant & \TableHead{Success (\%) $\uparrow$} \\
\midrule
Base model (\method{}) & \TableBest{98.4} \\
\midrule
Frozen encoder & 93.9 \\
w/o policy prediction & 98.2 \\
w/o world prediction & 97.1 \\
w/o motion alignment & 94.2 \\
Action imitation only & 88.0 \\
Per-view state tokens & 93.2 \\
\bottomrule
\end{tabularx}

\end{table}

\subsection{Experimental setup}
\label{sec:setup}
\label{sec:implementation}

\paragraph{Benchmarks.}
LIBERO comprises Spatial, Object, Goal, and Long (LIBERO-10), each with
ten language-guided manipulation tasks~\cite{liu2023libero}.
We evaluate the 16,000-update EMA checkpoint on 50 initial states per
task with trial-specific rollout seeds, totaling 2,000 trials, and
report suite and overall success with different random seeds.
RoboTwin 2.0 contains 50 bimanual manipulation tasks~\cite{chen2025robotwin}.
We train Small and Base models for 200,000 updates using 50 Clean and
500 Random demonstrations per task, sampling the two conditions
with equal probability.
We evaluate each model on Clean and Random with 100 trials per task
in each condition and report their mean success
(\cref{tab:robotwin_results}).

\paragraph{Training data and control.}
We use Fast-WAM's preprocessed LIBERO
demonstrations~\cite{yuan2026fast}, with external and wrist RGB at
$224\times224$ and operational space control (OSC) actions for
end-effector motion and gripper actuation.
For RoboTwin, head and both wrist cameras accompany recorded
world-frame end-effector positions, quaternion orientations, and
gripper opening for each arm.
We re-render demonstrations on a uniform simulation-time grid to
correct nonuniform capture intervals and align RGB with dense pose labels.
Training uses a 12-state context on both datasets.
LIBERO samples RGB at 10\,Hz and actions at 20\,Hz, executing its full
eight-action chunk before the next query.
RoboTwin samples visual states at $8.33$\,Hz from $16.67$\,Hz renderings
and predicts 24 pose targets at $50$\,Hz.
At deployment, its observation timestamps follow executed waypoint
progress using nominal demonstration intervals, as in
action--observation interleaving~\cite{li2026causal}; reaching a pose
can require additional physical execution time.
We use RoboScope Kit~\cite{wu2026roboscope} for faster evaluation.

\paragraph{Implementation.}
LIBERO uses 384D states and a six-block, 16-head predictor with
feed-forward width 4,096.
We initialize its backbone with DINOv3 ViT-S/16, freeze it for 1,000
updates, then adapt the final eight blocks.
The 0.09B Small and 0.37B Base RoboTwin models also adapt the final
eight visual blocks.
Our counts exclude the frozen SigLIP text encoder~\cite{zhai2023sigmoid}
and include its trainable projection.

The four-block action head decodes LIBERO OSC actions with
bidirectional attention across chunk queries.
For RoboTwin, each arm has current-pose queries that read $\mathbf{z}_t$
and future queries conditioned on policy features and language.
A causal mask lets future queries read the pose and action prefixes
while keeping these prefixes independent of future tokens.
Future queries interact bidirectionally within the chunk.
Each future end-effector position is recovered as
$\widehat{\mathbf{p}}_k=\mathbf{p}_{\mathrm{ref}}+\widehat{\Delta\mathbf{p}}_k$,
using the previous pose target as the reference for the chunk.
The reference is initialized from reset measurements and updated with
accepted targets during execution~\cite{li2026causal}.
This maintains continuity between chunks despite imperfect
waypoint tracking, while current-pose queries provide visual feedback
for correcting execution errors.
MSE supervises demonstrated LIBERO actions and RoboTwin current/future
position and gripper targets; orientation uses sign-invariant
quaternion supervision.

We use AdamW and BF16 with a global batch size of 64 on both datasets
and EMA decay 0.999.
World and policy velocity losses each have weight one.
LIBERO training takes approximately 2.0 hours on four A100 GPUs.
Full settings are in the Supplementary Material.

\paragraph{Baselines.}
We select baselines to assess success at different model sizes and
inference costs, with and without external embodied pretraining.
For LIBERO, we include OpenVLA and its OFT variant alongside
$\pi_{0.5}$~\cite{kim2024openvla,kim2025fine,intelligence2025pi_},
and compare against both video-based~\cite{li2026causal,kim2026cosmos,yuan2026fast}
and latent-predictive policies~\cite{chen2026lawam,lin2026jepa}.
For RoboTwin 2.0, we compare VLA and world action policies trained on
mixed Clean and Random demonstrations~\cite{black2024pi_0,shukor2025smolvla,zheng2026x,bi2026motus,li2026causal,yuan2026fast,ye2026starvla},
with the official Clean-only ACT and DP results as reference baselines~\cite{zhao2023learning,chi2025diffusion,chen2025robotwin}.
Baseline success rates in \cref{tab:main_results,tab:robotwin_results}
follow published evaluations under each work's training-data
and observation settings.

\subsection{Quantitative results}
\label{sec:main_results}
\label{sec:quantitative_results}
\label{sec:efficiency}

\begin{table*}[t]
\centering
\captionsetup[table]{position=top,skip=4pt}
\caption{\textbf{Frozen state and motion readouts on LIBERO.}
Native-width affine and residual-MLP heads recover current EEF position and action-conditioned displacement.
Continuity measures consecutive feature changes at 50\,ms intervals.}
\label{tab:representation_probes}
\TableStyle
\renewcommand{\TableDecimalFormat}{3.3}
\setlength{\tabcolsep}{3pt}
\begin{tabular*}{\linewidth}{@{\extracolsep{\fill}}l d{5.0} *{9}{d{3.3}}@{}}
\toprule
& & \TableHead{Continuity $\uparrow$} & \multicolumn{2}{c}{EEF error (mm) $\downarrow$} & \multicolumn{2}{c}{Mean motion (mm) $\downarrow$} & \multicolumn{4}{c}{MLP motion (mm) $\downarrow$} \\
\cmidrule(lr){3-3}\cmidrule(lr){4-5}\cmidrule(lr){6-7}\cmidrule(l){8-11}
Visual interface & \TableHead{Dim.} & \TableHead{Cosine} & \TableHead{Affine} & \TableHead{MLP} & \TableHead{Affine} & \TableHead{MLP} & \TableHead{0.1\,s} & \TableHead{0.2\,s} & \TableHead{0.4\,s} & \TableHead{0.8\,s} \\
\midrule
DINOv3-S & 1536 & -0.18 & 29.5 & 23.4 & 7.7 & 5.5 & 2.3 & 3.8 & 6.1 & 9.9 \\
$\pi_{0.5}$ vision & 2304 & 0.07 & 30.5 & \TableSecond{21.4} & 7.3 & 5.9 & 2.4 & 4.0 & 6.5 & 10.5 \\
Fast-WAM VAE & 18816 & -0.13 & 40.6 & 25.9 & 11.9 & 11.0 & 5.2 & 8.6 & 12.4 & 17.9 \\
V-JEPA 2.1 & 2048 & -0.22 & \TableSecond{23.0} & 21.6 & 7.4 & 5.4 & 2.2 & 3.7 & 6.1 & 9.5 \\
\addlinespace[2pt]
JAM w/o Aggregator & 1536 & \TableSecond{0.20} & \TableBest{18.8} & \TableBest{17.8} & \TableBest{6.6} & \TableSecond{5.0} & \TableSecond{2.1} & \TableSecond{3.4} & \TableSecond{5.6} & \TableSecondLast{9.0} \\
\textbf{\method{}} & 384 & \TableBest{0.80} & 29.4 & 22.9 & \TableSecond{6.8} & \TableBest{4.8} & \TableBest{1.9} & \TableBest{3.2} & \TableBest{5.4} & \TableBest{8.8} \\
\midrule
Zero displacement & \TableDash & \TableDash & \TableDash & \TableDash & 55.5 & 55.5 & 16.1 & 31.8 & 61.8 & 112.4 \\
\bottomrule
\end{tabular*}
\end{table*}

\method{} achieves 98.4\% average success on LIBERO using RGB and
language without external embodied pretraining (\cref{tab:main_results}).
Performance is consistently high across Spatial, Object, and Goal
(99.2--99.6\%), with the more challenging Long suite reaching 95.0\%.
The 0.09B policy generates each action chunk in a single forward pass,
taking an average of 25.7\,ms on an A100.
\method{} therefore delivers success rates comparable to several
billion-parameter policies with a substantially smaller model and
faster inference.

RoboTwin~2.0 further tests \method{} on complex bimanual manipulation
under visual randomization.
The 0.37B Base model achieves 85.44\% success on Clean and 83.84\%
on Random, averaging 84.64\% (\cref{tab:robotwin_results}). 
Small achieves 74.84\% on Clean and 70.04\% on Random,
averaging 72.44\%.
With each multi-view observation represented by a single scene token,
Base outperforms the 3.3B $\pi_{0.5}$ policy on both Clean and Random.
The strongest VLA and video-based baselines retain higher success rates
in both conditions.

\subsection{Ablation study}
\label{sec:ablations}

We examine representation learning and predictive supervision through
six variants with the same initialization seeds, data sampling, and
16,000-update budget (\cref{tab:ablations}).
Retained world and policy velocity losses each have unit weight.

Visual adaptation and scene fusion contribute substantially to success.
Freezing the backbone while training the Aggregator reduces success
from 98.4\% to 93.9\%, while replacing the fused state with per-view
tokens gives 93.2\%.
Removing motion alignment yields 94.2\%, supporting the value of
linking latent changes to observed visual motion.

The complete objective also improves on action imitation alone,
which excludes transition prediction and both representation
constraints and reaches 88.0\%.
Within the predictive objective, removing world prediction gives
97.1\%, whereas removing policy prediction retains 98.2\%.
World prediction therefore has the larger contribution in these
ablations; the additional gain from policy prediction is modest.

\subsection{Representation analysis}
\label{sec:representation_experiments}
\begin{figure}[tbp]
    \centering
    \includegraphics[width=\linewidth]{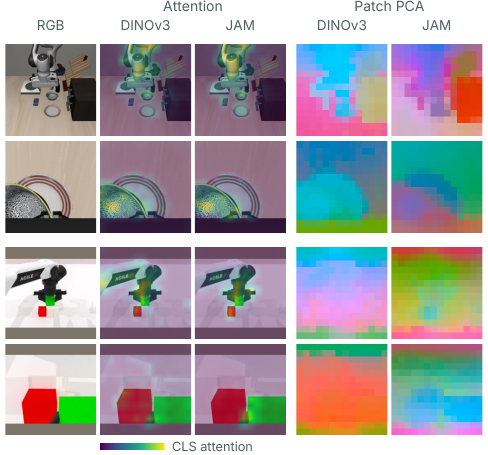}
    \caption{\textbf{Spatial features before and after adaptation.}
    External/wrist views from LIBERO (top two rows) and head/left-wrist
    views of RoboTwin RGB block sorting (bottom two) compare RGB,
    CLS attention, and patch PCA for DINOv3 and its JAM-adapted backbone.
    PCA bases and display colors stay fixed within each benchmark.}
    \label{fig:encoder_attention_main}
\end{figure}

The scene token retains motion information in a compact representation
(\cref{tab:representation_probes}).
Affine and residual-MLP readouts~\cite{maes2026leworldmodel,karmann2026motionjepa}
compare linear and nonlinear recovery of current EEF position and
action-conditioned displacement from frozen features at their native widths.
Displacements span four horizons from 0.1 to 0.8\,s.
Readouts use episode-disjoint training, development, and test sets
with training-only normalization; MLP results average three head initializations.
JAM w/o Aggregator denotes the jointly adapted DINOv3 features before
scene fusion and gives better current-position estimates.
After fusion, the 384D scene state achieves 4.8\,mm mean motion error,
compared with 5.4\,mm for V-JEPA~2.1.

Action perturbations test whether latent forecasts capture the resulting
change in physical motion.
Paired simulator rollouts start from identical states, and a fixed EEF
readout decodes the latent forecasts to compare predicted and simulated
trajectory changes.
Over 0.8\,s, response ADE is 3.9\,mm for the world model, compared with
4.7\,mm for a fitted transition and 6.6\,mm for zero response.
\Cref{fig:representation_visualizations} shows decoded forecasts.

Temporal continuity complements the physical readouts by characterizing
how consistently the representation evolves between observations.
The cosine between successive 50\,ms displacements is measured in the
original features, without projection or filtering.
Across 297 test demonstrations, JAM scores 0.80 versus 0.20 before
scene fusion, with more consistent local directions of change
(\cref{fig:latent_trajectories}).
Matched spatial features appear in \cref{fig:encoder_attention_main};
full protocols, object readouts, and head sensitivity are in the
Supplementary Material.

\section{Limitations}
\label{sec:limitations}

\method{} uses multi-view RGB for language-guided control without
proprioceptive input. Fusing the views into one scene token per
observation keeps the temporal history compact and imposes a
bottleneck on the spatial detail available to the policy. Near
contact, a small gripper--object offset can determine whether to
close the gripper or correct its approach. A compressed state can
preserve enough information to forecast the overall motion and
still obscure the local geometry that governs this choice.

Motion alignment is sensitive to the viewpoint from which change
is measured. Signed differences suppress unchanged appearance in
a fixed view~\cite{daithankar2026you}. In a moving wrist view, a
grasped object can remain nearly stationary in the image as table
texture shifts behind it. The difference target then mixes changes
in alignment with the placement site and apparent background motion.
Large residuals can therefore come from parts of the image with little
bearing on the next action.

Successful demonstrations concentrate supervision around nominal
trajectories, with sparse coverage of off-center approaches, misses,
and retries. A world model can forecast the recorded transitions
while its response to nearby controls remains weakly constrained.
That uncertainty matters at contact, where a small change in action
can determine whether a grasp succeeds and which correction is needed.

\section{Future work}
\label{sec:future_work}

Spatial detail and the length of an observation history compete for
the temporal model's token budget. A multiscale representation can
allocate patch tokens to recent frames for contact geometry and use
compact scene tokens for earlier context. Joint prediction and
regularization at both scales would allow the two representations
to develop together in feature space.

Large video collections can broaden the range of viewpoints and
camera motions used to train visual representations. Future-state
prediction from visual history and available language offers a
training signal for video without action labels. Action-labeled
robot transitions supply complementary evidence of how a specific
control changes the scene. Joint embedding gives both objectives
a shared representation, allowing action-conditioned dynamics to
refine the features learned across diverse videos.

An action-conditioned world model can serve as a compact
differentiable simulator in latent space. A loss on its predicted
successor sends gradients through the action Jacobian to the
proposed action chunk and then to the policy, even when the world
model is frozen. In an image-goal study on
OGBench-Cube~\cite{maes2026leworldmodel}, we froze the pretrained
encoder and world model and fitted the policy on separate
demonstrations. Given the recorded past controls and the proposed
action chunk, the world model predicted one transition. Policy
training minimized mean squared error between that prediction and
the encoded next observation. We compared closed-loop goal reaching
with behavior cloning using the same initialization and policy data.

Accurate forecasts along demonstrations can leave nearby action
responses weakly constrained. We checked these responses by comparing
model derivatives with finite differences of the same latent loss
under action perturbations from matched physics simulator states.
Paired perturbations, failed grasps, and retries can improve coverage
near contact. Multi-step rollouts would let a loss on a delayed
outcome supervise earlier actions, provided both state predictions
and action sensitivities remain accurate over the rollout. Joint
embedding can shape that state space alongside the dynamics to
distinguish outcomes such as stable grasps and near misses.

\section{Conclusion}
\label{sec:conclusion}
We presented \method{}, a Joint-Embedding Predictive Action Model that jointly learns multi-view scene states, future targets, and language-guided actions.
A shared causal predictor connects demonstrated dynamics to action generation over a compact scene history, with distributional regularization and motion alignment encouraging informative states.
The resulting 0.09B policy achieves 98.4\% average success on LIBERO, while its 0.37B variant achieves 84.64\% across RoboTwin~2.0 Clean and Random conditions.
Control ablations support the benefit of joint predictive training, and frozen readouts characterize the state and motion information retained in the learned representation.
Together, these findings show that compact scene representations can support both predictive modeling and efficient language-guided control.

{\small
\bibliographystyle{ieeenat_fullname}
\bibliography{references}
\label{arxiv:references-end}
}

\clearpage
\nobalance
\appendix
\captionsetup[table]{position=top}
\section{Implementation details}
\label{app:implementation}

\subsection{Model and training configuration}
\label{app:training_checkpoints}

LIBERO and RoboTwin use the same encoder and predictor design with
dataset-specific deterministic action heads
(\cref{tab:implementation_config}).
The aggregator applies a linear layer, synchronized batch normalization,
GELU, and a projection to state width $D$ after concatenating class
and register tokens in camera order. The signed RGB differences use
the same channel scales as RGB and are encoded by the shared ViT
with a separate aggregator. Adapting the final ViT blocks limits
the activations stored for backpropagation.

\begin{table}[bp]
    \centering
    \TableStyle
    \setlength{\tabcolsep}{3pt}
    \caption{\textbf{Architecture, parameters, and training budgets.}
    RoboTwin counts include the pose-reference and current-pose
    modules in the action head. Totals include training-time readouts
    and exclude the common 110.27M frozen SigLIP encoder.}
    \label{tab:implementation_config}
    \begin{tabularx}{\linewidth}{@{}Xccc@{}}
        \toprule
        & & \multicolumn{2}{c}{RoboTwin} \\
        \cmidrule(l){3-4}
        Setting & LIBERO & Small & Base \\
        \midrule
        DINOv3 backbone & ViT-S/16 & ViT-S/16 & ViT-B/16 \\
        Camera views & 2 & 3 & 3 \\
        Adapted ViT blocks & 8 & 8 & 8 \\
        State width $D$ & 384 & 384 & 768 \\
        aggregator hidden width & 1,536 & 1,536 & 3,072 \\
        Predictor blocks / heads & 6 / 16 & 12 / 8 & 12 / 16 \\
        Predictor head width & 64 & 64 & 64 \\
        Predictor FFN width & 4,096 & 2,048 & 4,096 \\
        Action head blocks / heads & 4 / 8 & 4 / 8 & 4 / 16 \\
        Action dimensions & 7 & 16 & 16 \\
        Actions per chunk & 8 & 24 & 24 \\
        \midrule
        \multicolumn{4}{@{}l}{\textit{Parameter counts (M)}} \\
        Vision backbone & 21.60 & 21.60 & 85.66 \\
        RGB aggregator & 6.49 & 9.44 & 37.76 \\
        Difference aggregator & 6.49 & 9.44 & 37.76 \\
        Shared predictor & 37.83 & 37.85 & 151.21 \\
        Latent-rate head & 1.18 & 1.18 & 4.73 \\
        Action head & 11.76 & 11.91 & 47.42 \\
        Text projection & 0.30 & 0.30 & 0.59 \\
        Motion alignment MLP & 0.39 & 0.39 & 1.57 \\
        RGB readout & 1.70 & 2.55 & 3.14 \\
        \addlinespace[2pt]
        \textbf{Total} & \textbf{87.74} & \textbf{94.67} & \textbf{369.84} \\
        Trainable after adaptation & 80.35 & 87.28 & 340.89 \\
        \midrule
        \multicolumn{4}{@{}l}{\textit{Training budget}} \\
        Training updates & 16,000 & 200,000 & 200,000 \\
        GPUs $\times$ batch per GPU & $4\times16$ & $8\times8$ & $8\times8$ \\
        \bottomrule
    \end{tabularx}
\end{table}

\paragraph{Training and evaluation.}
On LIBERO, each 16,000-update run takes about two hours in BF16 on
four A100 GPUs. The representation and forecast analyses use frozen
EMA weights at this training budget. On RoboTwin, Small and Base
sample Clean and Random demonstrations with equal probability from
50 Clean and 500 Random demonstrations per task. We evaluate both
models on 100 trials per task in each condition.

\paragraph{Temporal supervision.}
Each 16-observation window supplies up to 15 next-state transitions
and 12 policy anchors. Both branches process causal scene prefixes.
At each position, the world branch cross-attends to the demonstration
controls up to the next sampled observation, using their relative
onsets and durations. The policy branch cross-attends to the instruction
at every position. From the resulting feature it predicts a velocity
to the demonstrated chunk endpoint. The action head reads this feature
and the current scene token to regress the entire chunk in parallel.
The transition residual backpropagates through both encoded endpoints.

With stride two, the world interval is 0.10\,s on LIBERO (two OSC
controls) and 0.12\,s on RoboTwin (six absolute pose targets).
The respective policy horizons are 0.40 and 0.48\,s, each four sampled
intervals. The transition and action losses use anchors with complete
target intervals within one episode.

\begin{figure}[tbp]
    \centering
    \includegraphics[width=\linewidth]{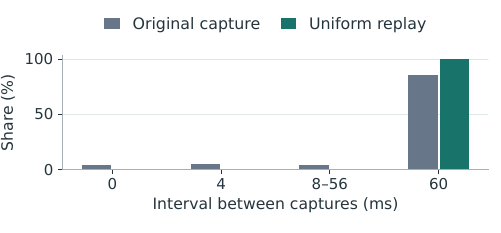}
    \caption{\textbf{Uniform replay fixes the time between RGB frames.}
    Physics ticks recovered under the original capture rule and the uniform
    replay are compared on the same five demonstrations per task and
    condition across 50 RoboTwin tasks.}
    \label{fig:robotwin_capture_timing}
\end{figure}

\paragraph{RoboTwin capture timing.}
The original RoboTwin recorder saves frames at motion primitive
boundaries and restarts its periodic capture counter inside each
primitive~\cite{chen2025robotwin}. This introduces gaps shorter than
60\,ms, including duplicate captures at the same physics tick.
In a sample of 500 demonstrations spanning both conditions,
14.1\% of original capture intervals differ from 60\,ms and 4.6\%
have zero duration (\cref{fig:robotwin_capture_timing}).
With frame indices alone, identical strides can cover different
physical durations and provide inconsistent supervision for
latent velocity and action-conditioned transitions.
We replay the saved expert plans on a shared physics clock, rendering
RGB every 60\,ms and recording end-effector poses and gripper states
every 20\,ms. Each RGB frame coincides with a
recorded pose sample, so the velocity denominator and pose targets
refer to the same physical interval.

\subsection{Action labels}

LIBERO's native OSC targets already describe local end-effector
motion and gripper actions, so we retain them with min--max scaling.
RoboTwin provides absolute waypoint poses. An arm localization error
can translate a whole chunk of predicted poses. If that error
changes between queries, the next chunk can start with a jump even
when each chunk is internally smooth.

We use relative end-effector targets~\cite{yuan2026qwen}, with the
last accepted pose of each arm as a fixed reference for the next
chunk. The first predicted offset then specifies the move from
the preceding target. The translation label is
$\mathbf{p}_k-\mathbf{p}_{\mathrm{ref}}$ in world axes, the rotation
target is $q_k q_{\mathrm{ref}}^{-1}$, and the gripper target is an
absolute opening fraction. A common shift of the start and target
positions cancels in the translation labels, so similar movements can
share supervision across the workspace. The terminal displacement and
the policy's latent transition describe motion and scene change over
the same horizon.

During training, the recorded pose at the observation serves as the
reference an accurately tracked target would provide. We perturb that
reference in translation and rotation, then recompute the offsets to
the same future poses. This exposes the action head to discrepancies
between the visual pose and its retained reference.

\begin{figure}[htbp]
    \centering
    \includegraphics[width=\linewidth]{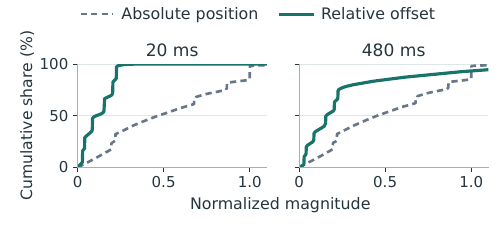}
    \caption{\textbf{Relative offsets spread with lead time.}
    Curves show the fraction of coordinates with magnitude at most
    the horizontal value. Both representations use the same 47,272
    origins with complete chunks from the 500 demonstrations in
    \cref{fig:robotwin_capture_timing}. Offsets use the recorded pose at
    the origin. Each representation is scaled over all 24 waypoints.}
    \label{fig:robotwin_translation_labels}
\end{figure}

We scale each translation coordinate using the midpoint and
half-range of its 1st and 99th percentiles, pooled across lead times,
with a 1\,cm scale floor. For the same Clean and Random sample,
99.0\% of normalized first-waypoint offsets lie within $\pm0.25$,
compared with 34.4\% of absolute coordinates
(\cref{fig:robotwin_translation_labels}). The offset distribution
broadens at the final waypoint as the arm has more time to move.
The concentration of early labels near the retained target gives
the action head a consistent starting point across the workspace.

\subsection{Regularization and optimization}

We pool scene and difference embeddings separately across $B$
windows of length $L=16$. If $m_{b,j}$ indicates a valid slot, we
gather and shuffle $N=\sum_{b,j}m_{b,j}$ descriptors and split them
into $\lceil N/256\rceil$ nearly equal pools. With $B=64$ on LIBERO,
a full scene batch forms four pools of 256 descriptors.

We project each pool into 16 fixed subspaces using matrices with
orthonormal rows and output dimension $d=D/16$~\cite{zhao2026sub},
then apply VISReg~\cite{wu2026visreg} in each subspace.
For $n$ projected vectors with mean $\boldsymbol{\mu}$ and
coordinate-wise RMS deviation $\boldsymbol{\sigma}$, we standardize
the vectors with the scale detached. Let $s_{(i),r}$ be the $i$th
sorted scalar projection along random unit direction $r$. With
$M=2{,}048$ directions and standard normal CDF $\Phi$, the loss is
\begin{equation}
\begin{aligned}
\mathcal V
&=\frac{\|\boldsymbol{\mu}\|_2^2
      +\|\boldsymbol{\sigma}-\mathbf{1}\|_2^2}{d}
  +0.75\,\mathcal{L}_{\mathrm{shape}},\\
\mathcal{L}_{\mathrm{shape}}
&=\frac{1}{nM}\sum_{r=1}^{M}\sum_{i=1}^{n}
  \left[s_{(i),r}-\Phi^{-1}\!\left(\frac{i}{n+1}\right)\right]^2 .
\end{aligned}
\label{eq:appendix_visreg}
\end{equation}
The smaller shape weight reduces pressure to match Gaussian quantiles
in a finite demonstration pool.

Both transition losses measure latent velocity in units of change
per 0.1\,s, using the same scale for the two prediction horizons.

\begin{table}[tbp]
    \centering
    \TableStyle
    \caption{\textbf{LIBERO optimization and loss weights.}
    Settings shared across the 16,000-update runs.}
    \label{tab:libero_optimization}
    \begin{tabularx}{\linewidth}{@{}Xr@{}}
        \toprule
        Setting & Value \\
        \midrule
        Updates & 16,000 \\
        Global batch size & 64 \\
        Devices & 4 A100 GPUs \\
        Training precision & BF16 mixed \\
        Optimizer & AdamW \\
        Prediction/action peak LR & $10^{-4}$ \\
        Backbone peak LR & $5\times10^{-5}$ \\
        Weight decay & 0.01 \\
        Adam $(\beta_1,\beta_2)$ & $(0.9,0.999)$ \\
        Initial backbone freeze & 1,000 updates \\
        LR warm-up & 500 updates \\
        LR decay & Cosine \\
        Minimum LR & $10^{-6}$ \\
        Model/action gradient clipping & 1.0 \\
        Evaluation EMA decay & 0.999 \\
        \midrule
        World prediction & 1.0 \\
        Control policy prediction & 1.0 \\
        Action imitation & 1.0 \\
        Motion alignment & 1.0 \\
        State distribution & 2.0 \\
        Difference distribution & 4.0 \\
        Gripper factor within action loss & 0.1 \\
        \bottomrule
    \end{tabularx}
\end{table}

\subsection{Closed-loop policy inputs}

On both benchmarks, the control policy replans from multi-view RGB
history and the instruction without proprioceptive input. It retains
up to twelve scene tokens on the stride phase
of the latest observation and rebuilds its context as old tokens leave
the window. On LIBERO, the policy executes the full chunk of eight
OSC controls over 0.40\,s before replanning and encodes a new
observation every two controls.

On RoboTwin, the action head infers the current end-effector pose
from the scene token. Each arm's waypoint reference starts from the
measured pose at reset and tracks the last pose target accepted by
the planner. The gripper reference follows the issued opening.
Each attempted waypoint advances the nominal clock by 20\,ms, and
the executor captures RGB every third attempt after updating the
references. The policy uses every second such observation on the
current stride phase. The executor attempts all 24 waypoint targets
in the chunk before replanning, covering 0.48\,s on the nominal clock.
The planner can take more physical time to reach a waypoint.

\section{Extended evaluation}
\label{app:extended_evaluation}
\setcounter{dbltopnumber}{4}

\paragraph{LIBERO evaluation and ablations.}
We average success rates across training seeds. For LIBERO, we
evaluate the EMA weights on the same 50 fixed initial states per task
for each training run.
The ablations share the training seeds, data sampling, and
16,000-update budget. Each loss ablation sets the named term to zero
and retains unit weights for the remaining velocity losses. Action
imitation alone removes both velocity losses, motion alignment, and
both distribution losses. Freezing the ViT leaves the aggregator
trainable, while the per-view variant gives the predictor one token
per camera.

\paragraph{RoboTwin baseline sources.}
We use the RoboTwin benchmark results for ACT and DP~\cite{chen2025robotwin}
and the released StarVLA-OFT evaluation~\cite{ye2026starvla}.
The results for $\pi_0$, $\pi_{0.5}$, LingBot-VA, and Fast-WAM
come from Fast-WAM~\cite{yuan2026fast}. The Motus and X-VLA scores
come from Motus~\cite{bi2026motus}, and the SmolVLA scores from
FastOPD~\cite{oh2026fastopd}.

\subsection{Extended encoder comparison}
\label{app:frozen_probes}
\begin{table*}[tp]
\centering

\TableStyle
\renewcommand{\TableDecimalFormat}{3.4}
\setlength{\tabcolsep}{4pt}
\caption{\textbf{Extended comparison across 15 visual interfaces.}
Current-state readouts use one RGB observation and displacement
readouts use one or nine observed frames per camera.
Each uses a 384D feature input. Results average three MLP seeds.
Dashes denote unmeasured history settings.}
\label{tab:historical_encoder_coverage}
\begin{tabular*}{\linewidth}{@{\extracolsep{\fill}}l *{5}{d{3.4}}@{}}
\toprule
& \multicolumn{3}{c}{Current-state error $\downarrow$} & \multicolumn{2}{c}{Future displacement ADE (mm) $\downarrow$} \\
\cmidrule(lr){2-4}\cmidrule(l){5-6}
Visual interface & \TableHead{EEF (mm)} & \TableHead{Finger (mm)} & \TableHead{Joint (rad)} & \TableHead{One observation} & \TableHead{Nine observations} \\
\midrule
DINOv2-S & 29.2 & 3.18 & 0.052 & 14.91 & 13.13 \\
DINOv3-S & 30.2 & 3.17 & 0.052 & 14.58 & 12.88 \\
DINOv3-B & 29.9 & 2.97 & 0.054 & 14.56 & 12.82 \\
SigLIP2-B & 35.5 & 3.84 & 0.078 & 15.69 & 13.83 \\
R3M-R50 & 23.6 & 3.24 & 0.051 & 13.69 & 12.18 \\
VC1-B & 23.4 & 2.83 & 0.041 & 14.16 & 12.57 \\
SD image VAE & 32.0 & 2.08 & 0.073 & 15.43 & \TableDash \\
\addlinespace[2pt]
Wan2.1 VAE & 25.8 & 2.13 & 0.049 & 14.02 & 10.27 \\
V-JEPA2-L mean & 28.2 & 3.50 & 0.060 & 14.45 & \TableBest{8.40} \\
V-JEPA2-L spatial & 28.6 & 2.55 & 0.061 & 14.16 & \TableSecondLast{8.85} \\
$\pi_{0.5}$ mean & 22.8 & 2.11 & 0.040 & 12.55 & \TableDash \\
$\pi_{0.5}$ spatial & 24.3 & \TableBest{1.78} & \TableBest{0.036} & 12.19 & \TableDash \\
Fast-WAM VAE & 25.7 & \TableSecond{1.88} & 0.053 & 14.45 & 9.49 \\
\addlinespace[2pt]
JAM w/o aggregator & \TableBest{20.5} & \TableBest{1.78} & \TableSecond{0.037} & \TableSecond{12.15} & 10.97 \\
\textbf{\method{}} & \TableSecond{22.4} & 1.97 & 0.046 & \TableBest{10.94} & 9.13 \\
\bottomrule
\end{tabular*}

\end{table*}

We repeat the comparison at a common feature width to control the
input size of the readout. The visual interfaces span image,
image--text, and embodied encoders, image and video VAEs, and
predictive video encoders~\cite{oquab2023dinov2,tschannen2025siglip,nair2022r3m,majumdar2023we,rombach2022high,wan2025wan,assran2025v}.
We fit unwhitened PCA on the readout training split to reduce wider
descriptors to 384 dimensions. Image histories are concatenated and
then projected, while video encoders process the observed clip.
These displacement readouts use RGB alone and predict jointly
across horizons from 0.1 to 0.4\,s.

The fused token has the lowest displacement error from one
observation, while V-JEPA2 leads when the readout has access to a
nine-frame history (\cref{tab:historical_encoder_coverage}). Compared
with the adapted pre-fusion features, the fused state improves
displacement estimates in both settings, while the pre-fusion
features yield more accurate current EEF position.

\subsection{Frozen representation probes}
\label{app:native_probes}

\paragraph{State and motion.}
We fit ridge and residual MLP heads~\cite{karmann2026motionjepa}
to frozen visual features at their native widths. All interfaces
see the same synchronized LIBERO views, with V-JEPA~2.1 using its
single-image path~\cite{mur2026v}. Matching CLS and mean-patch
descriptors lets us compare pretrained DINOv3 with the adapted backbone.
The fused scene token tests the representation used by the policy.
The JAM backbone was trained on the demonstrations, and we hold
out complete episodes when evaluating the readout heads. We fit
normalization on the training split and select heads on a separate
development split.

Current-state heads predict end-effector (EEF) position, finger
separation, and joint angles. Motion heads also receive the recorded
controls and predict EEF displacement over horizons from 0.1 to
0.8\,s. An actions-only baseline measures how much the visual state
adds to the same controls. We average within episodes and weight tasks
equally, with paired intervals from resampling tasks and episodes.

The fused token improves on controls alone and gives the lowest mean
MLP motion error. The adapted features before fusion retain more
precise current state information, including gripper and joint state
(\cref{tab:native_state_details}). The motion advantage over the
pre-fusion descriptor is small at the longest horizon with the
standard head. A wider LARY head also favors the fused state at
0.8\,s~\cite{nie2026lary}.
\begin{table}[tbp]
\centering
\TableStyle
\caption{\textbf{Gripper and joint readouts from frozen features.}
Both heads use a single observation.}
\label{tab:native_state_details}
\begin{tabular*}{\linewidth}{@{\extracolsep{\fill}}l *{2}{d{2.2}} *{2}{d{1.3}}@{}}
\toprule
& \multicolumn{2}{c}{Finger (mm) $\downarrow$} & \multicolumn{2}{c}{Joint (rad) $\downarrow$} \\
\cmidrule(lr){2-3}\cmidrule(l){4-5}
Interface & \TableHead{Affine} & \TableHead{MLP} & \TableHead{Affine} & \TableHead{MLP} \\
\midrule
DINOv3-S & 6.34 & 2.98 & 0.080 & 0.045 \\
$\pi_{0.5}$ vision & 3.93 & 2.04 & 0.071 & 0.036 \\
Fast-WAM VAE & 3.17 & 2.58 & 0.116 & 0.057 \\
V-JEPA 2.1 & 4.97 & 2.79 & 0.063 & 0.037 \\
JAM w/o aggregator & 2.33 & 1.63 & 0.056 & 0.034 \\
\textbf{\method{}} & 2.45 & 1.78 & 0.074 & 0.045 \\
\bottomrule
\end{tabular*}
\end{table}

\paragraph{Temporal continuity.}
We measure the cosine between consecutive feature displacements in
native coordinates, omitting near-zero changes. The fused state
changes in more consistent directions than the other interfaces
across the sampling intervals in \cref{tab:temporal_continuity}.
\begin{table}[tbp]
\centering

\TableStyle
\renewcommand{\TableDecimalFormat}{3.3}
\caption{\textbf{Temporal continuity across sampling intervals.}
We report the cosine between successive feature displacements at each sampling interval.}
\label{tab:temporal_continuity}
\begin{tabular*}{\linewidth}{@{\extracolsep{\fill}}l d{3.3} d{3.3} d{3.3}@{}}
\toprule
Visual interface & \TableHead{50\,ms} & \TableHead{100\,ms} & \TableHead{200\,ms} \\
\midrule
DINOv3-S & -0.18 & -0.21 & -0.19 \\
$\pi_{0.5}$ vision & 0.07 & 0.19 & 0.20 \\
Fast-WAM VAE & -0.13 & -0.30 & -0.35 \\
V-JEPA 2.1 & -0.22 & -0.09 & 0.04 \\
JAM w/o aggregator & \TableSecond{0.20} & \TableSecond{0.29} & \TableSecondLast{0.28} \\
\method{} & \TableBest{0.80} & \TableBest{0.79} & \TableBest{0.60} \\
\bottomrule
\end{tabular*}
\end{table}

\paragraph{Action responses.}
We test whether latent forecasts capture the physical effect of a
change in control. We replay recorded policy rollouts, branch the
simulator from the same state, and perturb one translation axis.
The world model and a residual MLP fitted to next-state displacements
receive the same histories and control sequences. A fixed EEF readout
decodes both recursive forecasts. Response error compares the predicted
change between the altered and factual trajectories with the
change observed in simulation.

The world model lowers response and absolute-path errors for both
readouts (\cref{tab:action_responses}). With the MLP readout, the paired
reduction in response ADE relative to the fitted transition is
0.76\,mm (95\% CI $[0.60,0.91]$).
\begin{table}[t]
\centering
\TableStyle
\renewcommand{\TableDecimalFormat}{3.2}

\caption{\textbf{Responses to controlled action changes.}
At 567 origins, we compare altered-minus-factual EEF response and absolute path error.
ADE averages eight future points, and EPE is measured at 0.8\,s.}
\label{tab:action_responses}
\begin{tabular*}{\linewidth}{@{\extracolsep{\fill}}l*{4}{d{3.2}}@{}}
\toprule
 & \multicolumn{2}{c}{Response (mm) $\downarrow$} & \multicolumn{2}{c}{Absolute path (mm) $\downarrow$} \\
\cmidrule(lr){2-3}\cmidrule(l){4-5}
Predictor & \TableHead{ADE} & \TableHead{EPE} & \TableHead{ADE} & \TableHead{EPE} \\
\midrule
\multicolumn{5}{l}{\emph{Affine readout}} \\
World model & \TableBest{3.2} & \TableBest{4.5} & \TableBest{29.7} & \TableBest{30.5} \\
Fitted transition & \TableSecond{4.2} & \TableSecond{5.9} & \TableSecond{33.4} & \TableSecondLast{38.8} \\
Persistence & 6.6 & 8.8 & 64.8 & 98.8 \\
\midrule
\multicolumn{5}{l}{\emph{Residual MLP readout}} \\
World model & \TableBest{3.9} & \TableBest{5.4} & \TableBest{24.0} & \TableBest{25.6} \\
Fitted transition & \TableSecond{4.7} & \TableSecond{6.5} & \TableSecond{27.0} & \TableSecondLast{31.9} \\
Persistence & 6.6 & 8.8 & 61.0 & 97.5 \\
\bottomrule
\end{tabular*}
\end{table}

\paragraph{Target-object motion.}
On LIBERO-Object, the readout predicts object states in semantic
slots, and we score the slot corresponding to the instruction.
The fused state gives lower action-conditioned displacement error,
while the adapted features before fusion better recover the
object's current position (\cref{tab:object_probes}).
\begin{table}[tbp]
\centering
\TableStyle
\renewcommand{\TableDecimalFormat}{3.3}
\setlength{\tabcolsep}{2.5pt}
\caption{\textbf{Target-object readouts on LIBERO-Object (mm).}
Motion averages the four action-conditioned displacement errors on 60 test executions.}
\label{tab:object_probes}
\begin{tabular*}{\linewidth}{@{\extracolsep{\fill}}l *{4}{d{3.3}}@{}}
\toprule
& \multicolumn{2}{c}{Position $\downarrow$} & \multicolumn{2}{c}{Mean motion $\downarrow$} \\
\cmidrule(lr){2-3}\cmidrule(l){4-5}
Interface & \TableHead{Affine} & \TableHead{MLP} & \TableHead{Affine} & \TableHead{MLP} \\
\midrule
DINOv3-S & 25.45 & 15.47 & 6.71 & 3.82 \\
JAM w/o aggregator & \TableBest{13.95} & \TableBest{12.69} & \TableSecond{4.48} & \TableSecondLast{3.08} \\
\textbf{\method{}} & \TableSecond{15.28} & \TableSecond{15.14} & \TableBest{3.96} & \TableBest{2.97} \\
\midrule
Task/object mean & 154.31 & 154.31 & \TableDash & \TableDash \\
Actions only & \TableDash & \TableDash & 33.67 & 3.88 \\
Zero displacement & \TableDash & \TableDash & 43.50 & 43.50 \\
\bottomrule
\end{tabular*}
\end{table}

\begin{table*}[tp]
    \centering
    \begin{minipage}[t]{0.485\linewidth}
        \vspace{0pt}
        \centering
\TableStyle
\setlength{\tabcolsep}{3pt}
\caption{\textbf{LIBERO query workloads.}}
\label{tab:latency_protocol}
\begin{tabular*}{\linewidth}{@{\extracolsep{\fill}}lcccc@{}}
\toprule
Policy & RGB input & Chunk & Steps & Prec. \\
\midrule
OpenVLA & $1\times224^2$ & 1 & AR & BF16 \\
OpenVLA-OFT & $2\times224^2$ & 8 & 1 & BF16 \\
$\pi_{0.5}$ & $2\times224^2$ & 10 & 10 & BF16 \\
LaWAM & $2\times256^2$ & 8 & 10 & BF16 \\
LingBot-VA & $2\times128^2$ & 16 & $20{+}50$ & BF16 \\
Cosmos Policy & $2\times224^2$ & 16 & 5 & BF16 \\
Fast-WAM & $2\times224^2$ & 32 & 10 & BF16 \\
JEPA-WAM & $2\times384^2$ & 20 & 4 & BF16 \\
\method{} & $2\times224^2$ & 8 & 1 & FP32 \\
\bottomrule
\end{tabular*}

    \end{minipage}
    \hfill
    \begin{minipage}[t]{0.485\linewidth}
        \vspace{0pt}
        \centering
\TableCompact
\setlength{\tabcolsep}{1.2pt}
\caption{\textbf{RoboTwin query latency on A100.}}
\label{tab:robotwin_latency_protocol}
\begin{tabular*}{\linewidth}{@{\extracolsep{\fill}}lccccr@{}}
\toprule
Policy & RGB input & Chunk & Steps & Prec. & Mean (ms) $\downarrow$ \\
\midrule
$\pi_0$ & $3\times224^2$ & 50 & 10 & BF16 & 228.6 \\
$\pi_{0.5}$ & $3\times224^2$ & 50 & 10 & BF16 & 270.1 \\
StarVLA-OFT & $3\times224^2$ & 50 & 1 & BF16 & 69.6 \\
\addlinespace[2pt]
LingBot-VA & \shortstack{$8\,H:256\times320$\\$16\,W:128\times160$} & 32 & $25{+}50$ & BF16 & 7,208.8 \\
Motus & \shortstack{$384\times320$\\mosaic} & 16 & 10 & BF16 & 2,284.7 \\
Fast-WAM & \shortstack{$384\times320$\\mosaic} & 32 & 10 & BF16 & 505.3 \\
\addlinespace[2pt]
\method{} Small & $3\times224^2$ & 24 & 1 & FP32 & \textbf{37.6} \\
\method{} Base & $3\times224^2$ & 24 & 1 & FP32 & \underline{42.9} \\
\bottomrule
\end{tabular*}

    \end{minipage}
\end{table*}

\subsection{Systems measurements}
\label{app:systems_measurements}

We report mean latency over warmed, CUDA-synchronized batch-one
queries on a dedicated A100-SXM4 GPU. Each query starts with prepared
GPU inputs and ends with a native action chunk, including visual
encoding and action generation. The tables give each policy's
native workload and precision (\cref{tab:latency_protocol,tab:robotwin_latency_protocol}).
Mosaics combine three views, and H and W denote head and wrist cameras.
AR denotes autoregressive decoding. LingBot-VA lists separate video
and action step counts.

\method{} updates a cached scene history with incoming RGB and
generates a chunk in one forward pass using cached instruction features.
On RoboTwin, the timed query encodes the latest observation.
We use the configurations in
\cref{tab:implementation_config} with pretrained backbones and
initialized policy modules, and time $\pi_0$ and $\pi_{0.5}$ with
released RoboTwin checkpoints. Future-video decoding remains inside
the query for policies that use it, such as Motus.

\section{Representation visualizations}
\label{app:latent_visualizations}

\begin{figure*}[tp]
    \centering
    \includegraphics[width=\linewidth]{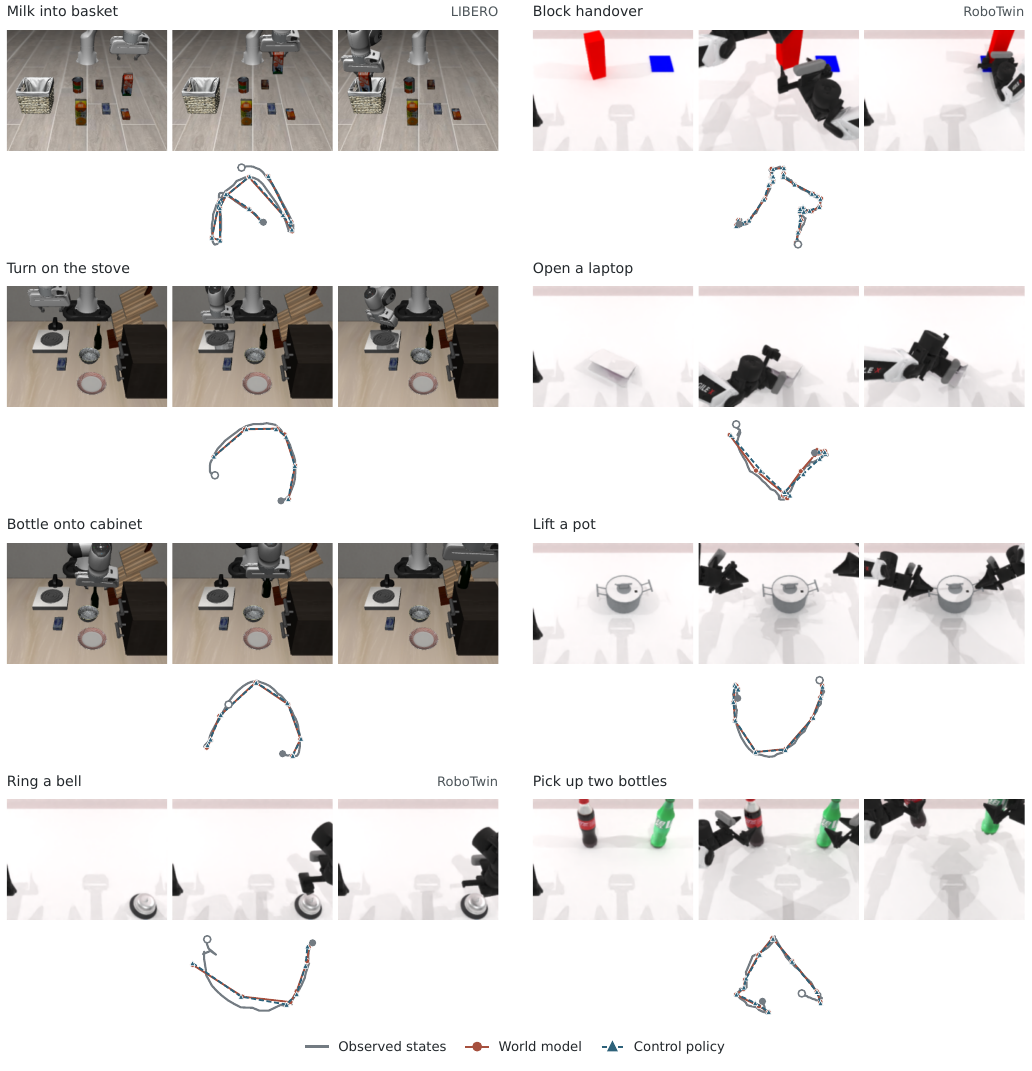}
    \caption{\textbf{Closed-loop latent forecasts across tasks.}
    Colored markers forecast executed chunk endpoints. The gray path
    shows observed states, with open and filled circles at its endpoints.
    Each panel uses a PCA fitted to that run's observed states.
    RGB frames mark the start, midpoint, and last complete endpoint.}
    \label{fig:supp_closed_loop_paths}
\end{figure*}

\paragraph{Closed-loop forecasts.}
\Cref{fig:supp_closed_loop_paths} extends the qualitative analysis
to full successful executions on LIBERO and prescreened RoboTwin scenes.
At each query, the control policy forecasts from the latest RGB history
and the instruction.
The world model uses the same observed history and the actions the
policy executes. We align both forecasts with the state reached at
the end of each completed action chunk.

\begin{figure*}[tp]
    \centering
    \includegraphics[width=\linewidth]{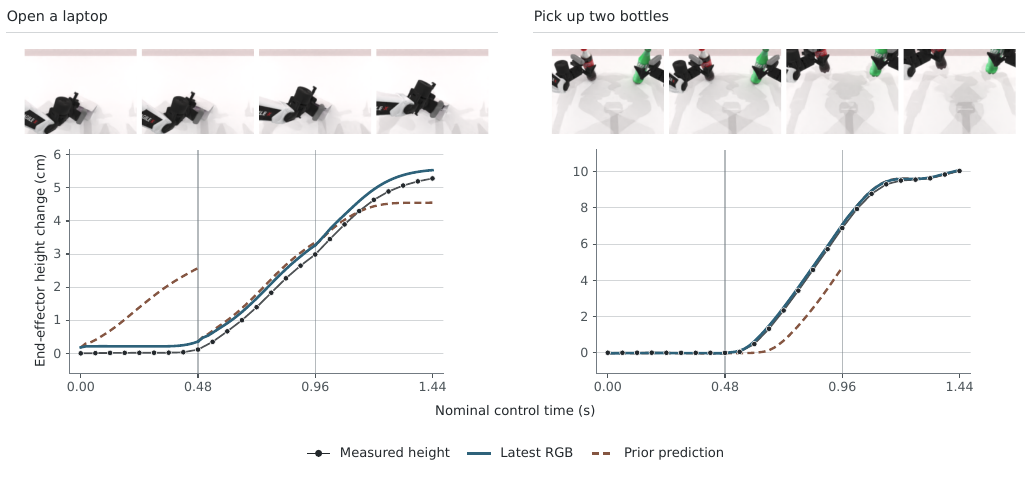}
    \caption{\textbf{Visual feedback reshapes the full action chunk.}
    Segments show 24 targets and dots give measured heights every
    third target. The left arm stays low before opening the laptop.
    The right arm follows the larger lift during bottle pickup.}
    \label{fig:supp_feedback_replans}
\end{figure*}

\paragraph{Action trajectories at replanning.}
\Cref{fig:supp_feedback_replans} shows the sequence of target poses
issued by the control policy within each action chunk. We replay the
action head with the preceding latent prediction in place of the latest
RGB token, using the same earlier observations, instruction, and last
accepted target pose. Each replay starts from the recorded reference
at its own query.

\begin{figure*}[tp]
    \centering
    \includegraphics[width=\linewidth]{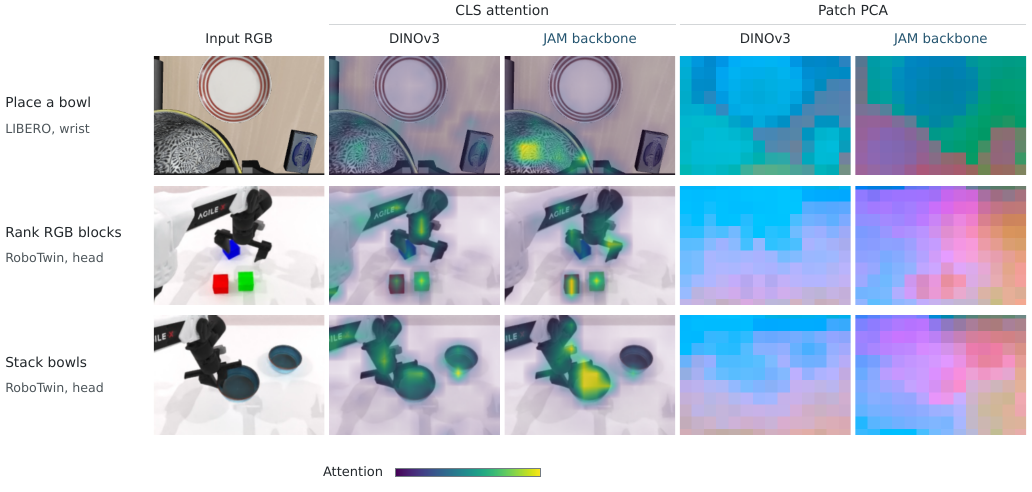}
    \caption{\textbf{Spatial features across three tasks.}
    Attention overlays share one scale. Patch PCA colors are fixed
    across frames and views for each encoder within each benchmark.}
    \label{fig:supp_spatial_features}
\end{figure*}

\paragraph{Spatial features.}
\Cref{fig:supp_spatial_features} compares pretrained DINOv3 with the
adapted backbone on matched frames. In bowl stacking, attention
shifts toward the bowl held by the gripper after adaptation.

\begin{figure*}[tp]
    \centering
    \includegraphics[width=\linewidth]{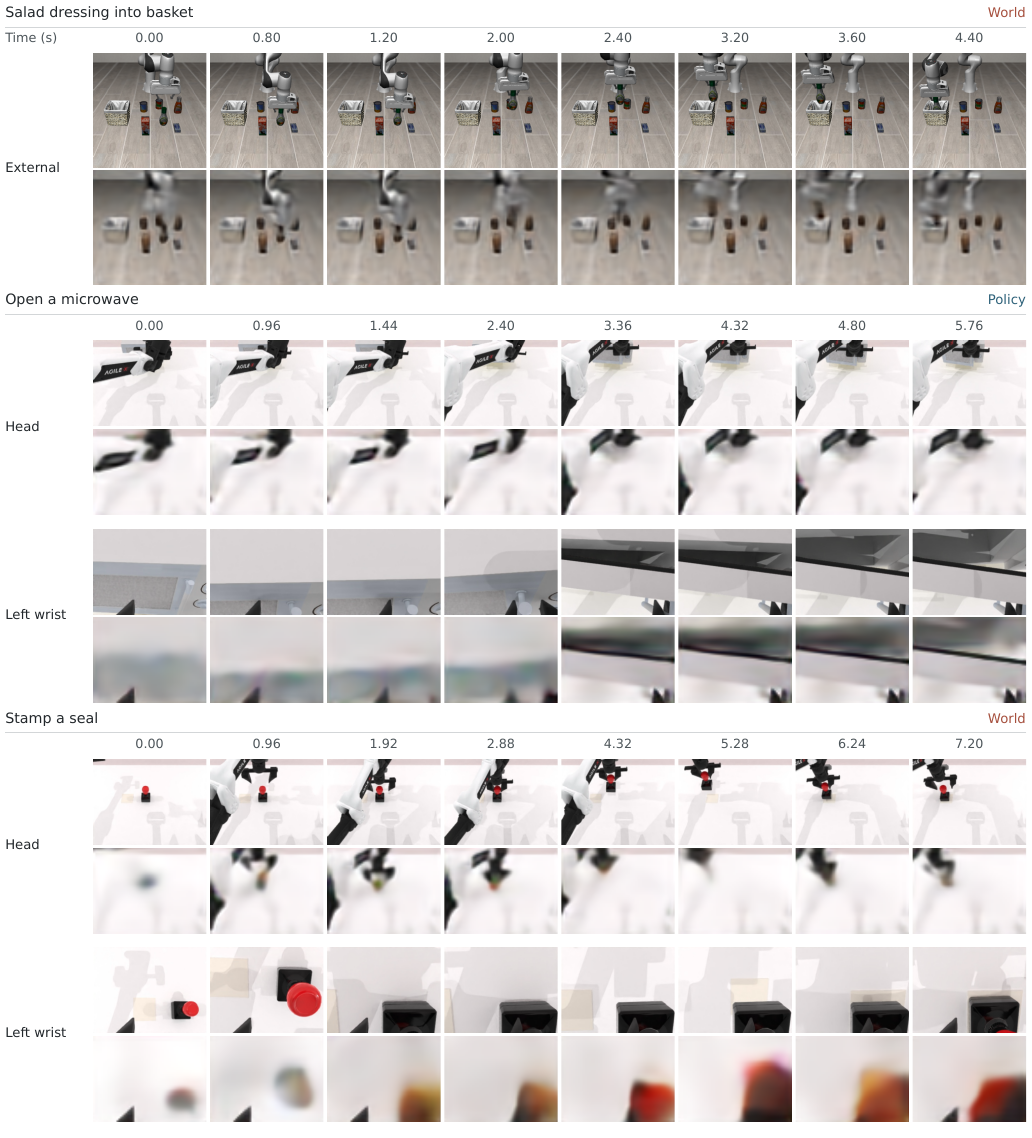}
    \caption{\textbf{Decoding latent forecasts across views.}
    Recorded RGB appears above each forecast. The first column
    decodes the observed state. RoboTwin rows show microwave opening
    from the instruction and stamping from demonstration actions.}
    \label{fig:supp_forecast_decodes}
\end{figure*}

\begin{figure*}[tp]
    \centering
    \includegraphics[width=\linewidth]{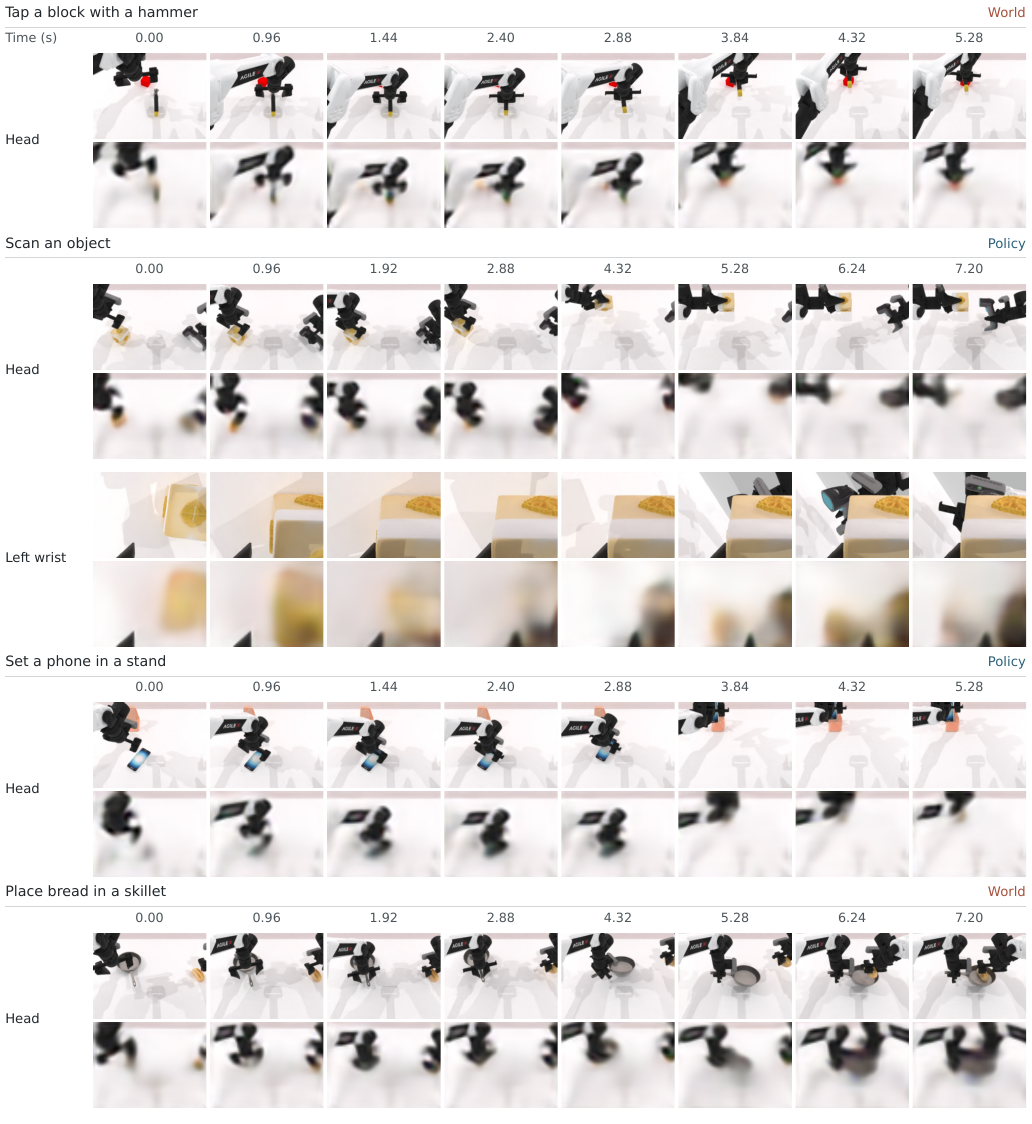}
    \caption{\textbf{Forecasts for tool use and coordinated manipulation.}
    The RoboTwin tasks use the layout of \cref{fig:supp_forecast_decodes}.
    The left wrist shows the approach during scanning.}
    \label{fig:supp_forecast_gallery}
\end{figure*}

\paragraph{RGB decodes.}
\Cref{fig:supp_forecast_decodes,fig:supp_forecast_gallery} use a fixed
RGB readout to visualize predicted states. On LIBERO, each forecast comes from a new
query during execution. On RoboTwin, forecasts start from a recorded
expert history and continue recursively in latent space.

\paragraph{Matching motion stages across executions.}
We test whether changes in the scene token identify the same stage
across closed-loop executions. Object positions define onset and
arrival at a 2.5\,cm threshold and the midpoint by path length.
All encoders receive the same camera frames. The reference descriptors
concatenate per-view features from DINOv2~\cite{oquab2023dinov2},
DINOv3~\cite{simeoni2025dinov3}, SigLIP~2~\cite{tschannen2025siglip},
the released LIBERO $\pi_{0.5}$ vision tower~\cite{intelligence2025pi_},
or the Wan2.2 VAE~\cite{wan2025wan}. The unfused descriptor uses the
per-view features of the adapted JAM backbone.

\begin{figure*}[tp]
    \centering
    \includegraphics[width=\linewidth]{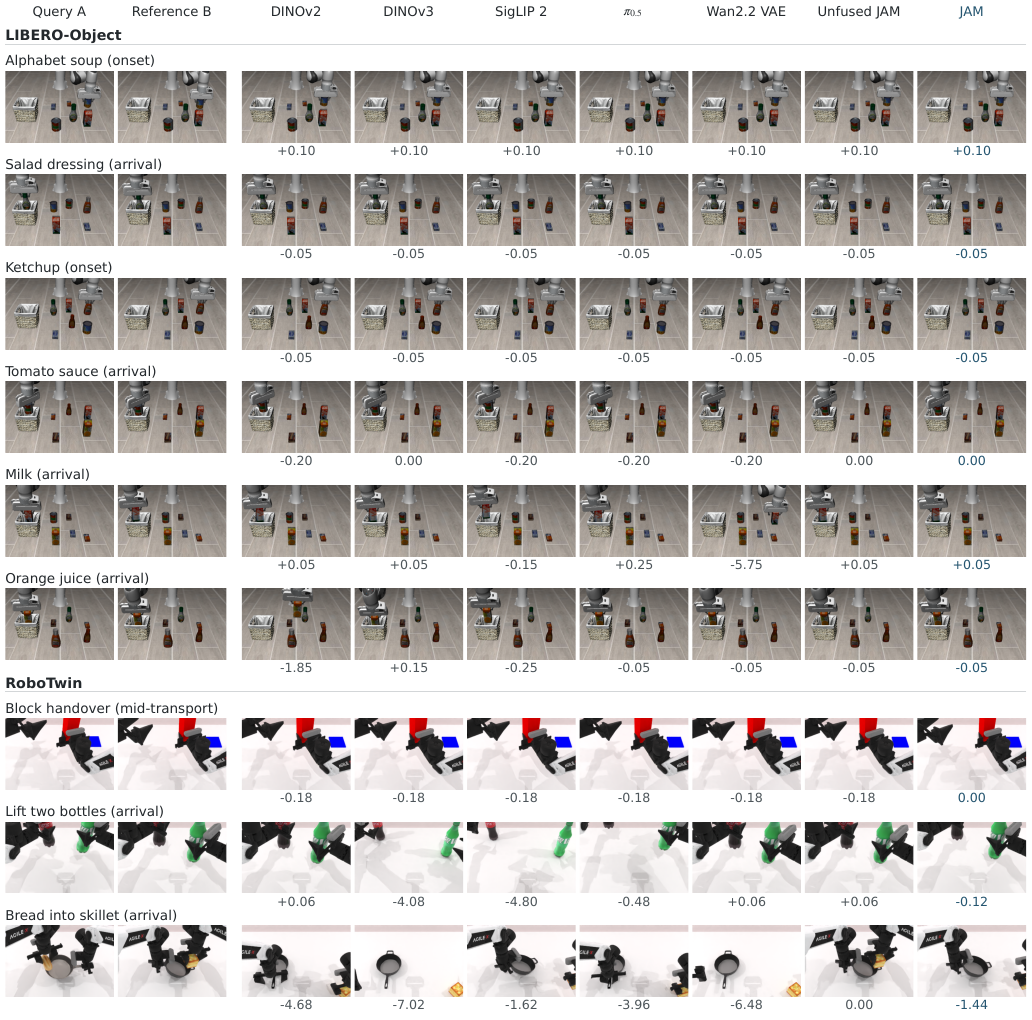}
    \caption{\textbf{Cross-trial motion retrieval across nine tasks.}
    Query A and Reference B show the same measured stage. Each
    encoder retrieves a frame from B using its short-term feature
    difference. The numbers give signed timing errors in seconds
    relative to Reference B.}
    \label{fig:supp_cross_episode_alignment}
\end{figure*}

\begin{figure*}[tp]
    \centering
    \includegraphics[width=\linewidth]{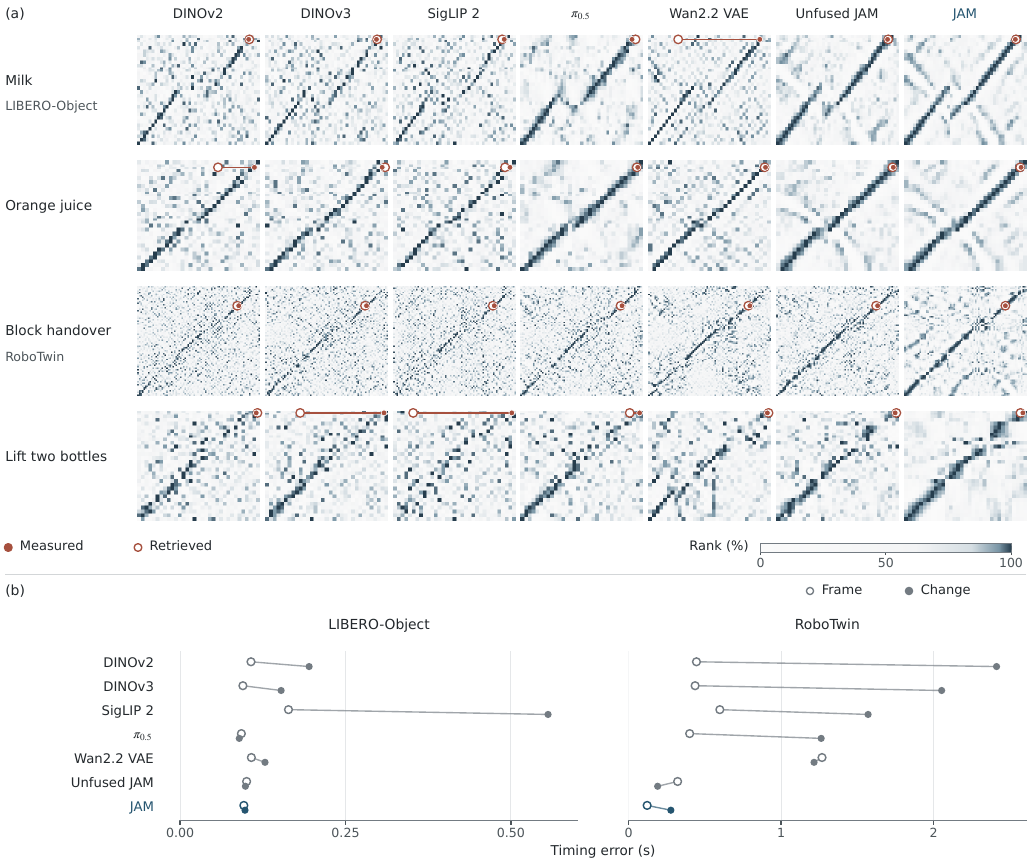}
    \caption{\textbf{Temporal correspondences and retrieval accuracy.}
    (a) Each map ranks cosine similarity between feature differences.
    The horizontal axis is reference time and the vertical axis is
    query time. Filled and open markers mark the measured and retrieved
    frames. (b) Mean absolute timing error across same-task pairs at
    onset, mid-transport, and arrival.}
    \label{fig:supp_alignment_maps}
\end{figure*}

\Cref{fig:supp_cross_episode_alignment} pairs the shortest and longest
measured transport in each task and shows the stage with the largest
time difference within the pair. Retrieval compares frame features
or their differences by cosine similarity. The difference lag and
search grid use 0.20\,s on LIBERO and 0.18\,s on RoboTwin's target-progress
clock.
\Cref{fig:supp_alignment_maps} summarizes all three stages over 118
LIBERO pairs and 14 RoboTwin pairs, weighting tasks equally.
On LIBERO, \method{} and $\pi_{0.5}$ have similar change-based timing
errors (0.098 and 0.090\,s). On RoboTwin, the fused token reaches
0.278\,s, compared with 1.217\,s for the Wan2.2 VAE and 0.191\,s before
fusion.

\end{document}